\ifdefined\XeTeXrevision\else\ifdefined\pdfoutput\pdfoutput=1\fi\fi
\documentclass[11pt,a4paper]{article}

\usepackage{apus_techreport}

\title{\textbf{APUS-Reflex4-10M: A Unified Foundation Architecture for Zero-CoT Multimodal Decision Modeling at 10M-Token Scale}}

\author{%
  \textbf{APUS AI Lab}\\[4pt]
  \normalsize Yipeng Cheng\quad
  Chuanqi Zhu\quad
  Xu Zhang\quad
  Xiaobo Deng
}

\date{Technical Report \;\textperiodcentered\; December 2026}

\begin{document}

\maketitle

\begin{abstract}
Next-generation autonomous agents must operate seamlessly across open-ended reasoning, high-frequency multimodal decision-making, and ultra-long horizon memory. Conventional monolithic serving paradigms collide with three structural barriers: (i) \textbf{generation--decision interference}, where jointly fine-tuning a generalist backbone on structured decision objectives perturbs native chat, coding, and tool-use distributions; (ii) \textbf{chain-of-thought (CoT) latency and overthinking}, where autoregressive verbal scratchpads introduce multi-second tail latency and can degrade perceptual or intuitive judgments; and (iii) \textbf{ultra-long context memory scaling}, where multi-million-token agent sessions exceed dense attention capacity.

We introduce \textbf{APUS-Reflex4-10M}, a \textbf{Decoupled Dual-Pathway Foundation Architecture} anchored on a checksum-pinned \texttt{Qwen4-35B-A3B} hybrid Mixture-of-Experts spine (35B backbone / 3B active per token; ${\approx}57.24\text{B}$ total snapshot elements including PLE, 27L ViT, and ${\approx}0.859\text{B}$ dedicated BF16 MTP; 30 Gated DeltaNet + 10 global QSA layers). By keeping \textbf{100\% of original backbone weights invariant by architectural design}, APUS-Reflex4-10M encodes each input token once per structured decision and executes refinement passes $T_2, T_3$ without re-encoding the backbone across three unified pillars:
\begin{enumerate}[leftmargin=1.5em,itemsep=1pt,topsep=1.5pt]
  \item \textbf{Dedicated Multimodal Decision Pathway:} Request-scoped FP32 surgical attention adaptation on 30 projections in layers \texttt{L28}--\texttt{L39} (bypassed during generation via \texttt{ContextVar} in isolated-adapter mode, or separated into dedicated native-decision projections in shard 33 of the unified snapshot) feeding a 64.12M-parameter bidirectional \texttt{\_DecisionHead} over text, GUI screenshots, and 6-frame videos across \texttt{choice}, \texttt{noul}, and \texttt{score} contracts.
  \item \textbf{One-Pass Zero-CoT Latent Refinement:} A 24.20M-parameter 6-slot recurrent module (\texttt{\_LatentLoop}) executing $T_1 \to T_2 \to T_3$ with zero thinking tokens and optional one-time projected sequence readback (\texttt{evidence\_kv}, capped at 8,192 tokens on long documents).
  \item \textbf{10M-Scale Sparse Memory Subsystem:} Integrated compatibility with our \textbf{HASA-2.0} sparse selector (\texttt{Mix-v6G-5G}, 20.70M params) and \textbf{APUS-FlashKV} tiered NVMe storage engine (detailed in a companion technical report), scaling single-H200 unified serving to a verified \textbf{10,485,760-token} context capacity with bit-exact output parity against standalone \texttt{Qwen4}+\texttt{Mix}.
\end{enumerate}

We establish \textbf{APUS Decision Benchmark V1} (10,000 questions across 8,500 disjoint parent scenes; 6,000 Dev and 4,000 sealed Confirm items). On V1 Dev ($n{=}5{,}400$), our 64M/$r{=}32$ six-arm baseline elevates same-H200 accuracy from $51.44\% \to 56.00\%$ ($+4.56\pp$, CI $[+3.33, +5.78]$), increases 5-way counterfactual dual-state accuracy $2.19\times$ ($42 \to 92/900$, $4.67\% \to 10.22\%$), and reduces NLL from $2.598 \to 1.107$ (outperforming a 5-fold CV temperature baseline at $1.217$). Our released \textbf{APUS-Reflex4-10M} (64M/$r{=}64$, 101.88M trainable params, 100K gold) reaches \textbf{59.63\%} T3 ($+8.00\pp$ over matched frozen Base $51.63\%$; $+1.52\pp$, $[+0.72, +2.33]$ over matched Mix15-100K; NLL $1.048$), achieves exact generation bypass across 16/16 probes and \texttt{0.0} max probability delta on 32/32 frozen decision probes, and delivers 109--171~ms P50 multimodal latency on a single H200 (\texttt{S50-R32}). Finally, we analyze pass-convergence dynamics, 200K/128M cross-modal scaling tradeoffs, and single-H200 10M runtime-capacity versus multi-depth recall boundaries---defining four follow-up evaluation tracks (\textbf{F1}--\textbf{F4}) and sealed \texttt{V1 Confirm} evaluation.
\end{abstract}

\vspace{4pt}
\noindent
\begin{minipage}[t]{0.24\textwidth}
  \kpicard{apusTeal}{+8.00 pp}{Matched V1 Dev (NLL 1.048)\\51.63\% $\to$ 59.63\% T3}
\end{minipage}\hfill
\begin{minipage}[t]{0.24\textwidth}
  \kpicard{apusNavy}{0\% Spine Drift}{101.88M Decision Pathway\\16/16 Gen Bypass Parity}
\end{minipage}\hfill
\begin{minipage}[t]{0.24\textwidth}
  \kpicard{apusBlue}{109--171 ms}{Zero-CoT P50 (1$\times$ H200)\\Text / GUI / 6-Frame Vid}
\end{minipage}\hfill
\begin{minipage}[t]{0.24\textwidth}
  \kpicard{apusAmber}{10.48M Context}{Unified 1$\times$ H200 Serving\\8K--10M Bit-Exact Parity}
\end{minipage}

\clearpage

\section{Introduction}
\label{sec:intro}

Frontier autonomous agents---spanning repository-scale software engineering, enterprise due diligence, high-frequency operational routing, and graphical user interface (GUI) control---operate across two fundamentally distinct cognitive regimes. One moment they synthesize code or long-horizon plans; the next they execute rapid-fire structured decisions: selecting an action among dozens of candidates, verifying a binary compliance predicate, assigning an ordinal quality rating, or grounding a visual element across screenshots and short video streams. Unifying both regimes inside a single production foundation model confronts three structural challenges:

\begin{enumerate}[leftmargin=1.6em,itemsep=2pt]
  \item \textbf{Generation--Decision Interference.} Fragmenting generation, perception, and routing across separate serving stacks breaks state continuity and doubles system complexity. Yet jointly fine-tuning a monolithic foundation model on structured decision objectives directly perturbs native chat, coding, and tool-use distributions---an effect we measure explicitly in \cref{sec:forensics}, where permanently merging $r{=}64$ decision weights into BF16 alters 503/600 short-generation outputs.
  \item \textbf{Chain-of-Thought Latency and Overthinking.} Casting every discrete choice or visual grounding step as autoregressive chain-of-thought (CoT) text generation introduces multi-second tail latency, unbounded inference variance, and scratchpad compliance exposure, while internal prior-generation observations on intuitive and perceptual panels motivated direct probabilistic scoring over unconditional verbal CoT.
  \item \textbf{Ultra-Long Context Memory Scaling.} Long-horizon agents must reason over multi-million-token codebases, financial filings, and execution logs where dense KV caches exceed HBM capacity. Alongside natively co-designed sparse-attention and SSD-KV architectures such as MFlashKV~\citep{minimax2026mflashkv} and MSA2~\citep{minimax2026msa2}, unifying 10M-scale memory with structured multimodal decisions demands a modular sparse-memory subsystem that scales context capacity without perturbing general-purpose backbone representations.
\end{enumerate}

\subsection{Architectural Philosophy: The Decoupled Dual-Pathway Foundation Architecture}

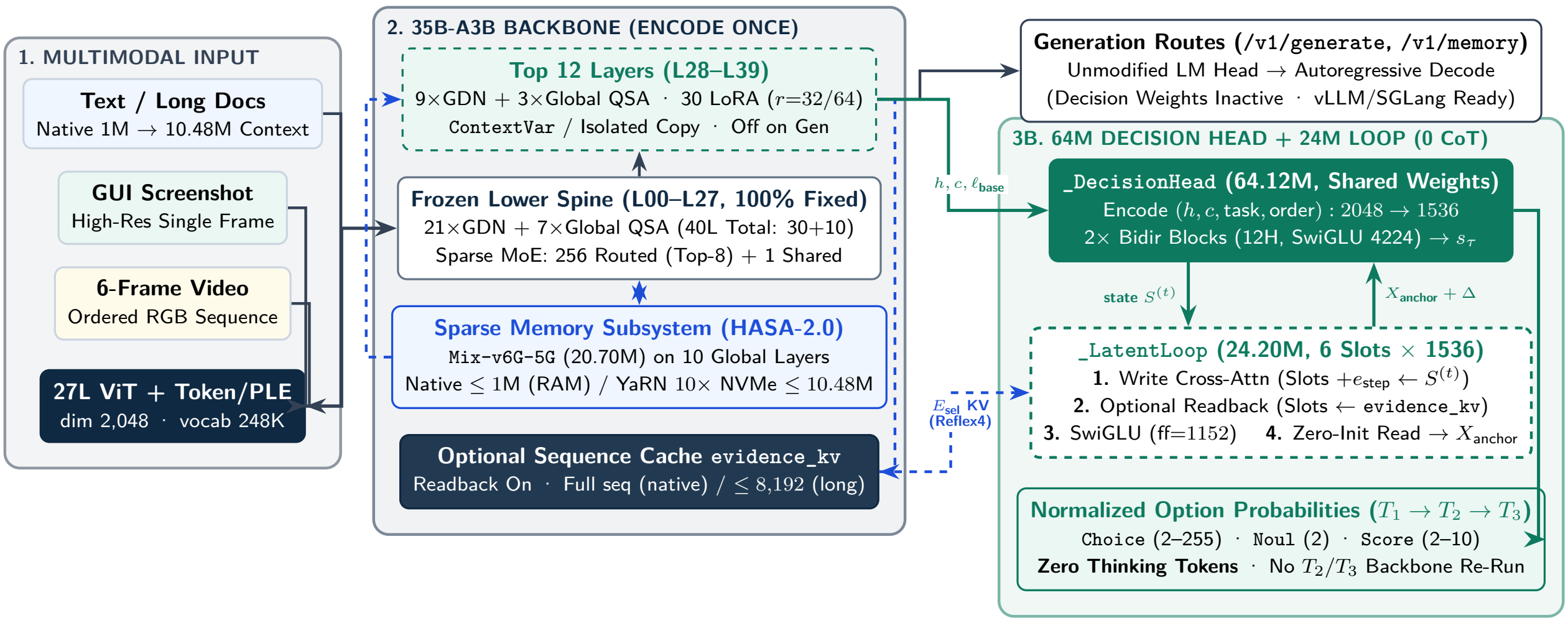
\begin{figure}[t]
\centering
\resizebox{\textwidth}{!}{%
\begin{tikzpicture}[
  font=\sffamily\footnotesize,
  >=Stealth,
  node distance=4mm and 7mm,
  box/.style={
    rectangle, rounded corners=3.5pt, draw=apusBorder, fill=white,
    line width=0.8pt, align=center, inner sep=5pt
  },
  stage/.style={
    rectangle, rounded corners=6pt, draw=#1!55!white, fill=#1!6!white,
    line width=1.1pt, inner sep=7pt
  },
  titletag/.style={
    font=\sffamily\scriptsize\bfseries, text=#1, anchor=north west
  },
  arr/.style={->, line width=1.1pt, draw=apusSlate},
  arrteal/.style={->, line width=1.25pt, draw=apusTeal},
  arrdash/.style={->, line width=1.1pt, dashed, draw=apusBlue}
]

\node[box, minimum width=3.1cm, fill=apusBlueLight] (in_txt) {\textbf{Text / Long Docs}\\{\scriptsize Native 1M $\to$ 10.48M Context}};
\node[box, minimum width=3.1cm, below=3mm of in_txt, fill=apusTealLight] (in_img) {\textbf{GUI Screenshot}\\{\scriptsize High-Res Single Frame}};
\node[box, minimum width=3.1cm, below=3mm of in_img, fill=apusAmberLight] (in_vid) {\textbf{6-Frame Video}\\{\scriptsize Ordered RGB Sequence}};
\node[box, minimum width=3.1cm, below=4mm of in_vid, fill=apusNavy, text=white, draw=apusNavy] (emb) {\textbf{27L ViT + Token/PLE}\\{\scriptsize dim 2,048 \textperiodcentered{} vocab 248K}};

\node[box, minimum width=4.8cm, right=11mm of in_txt, yshift=2mm, fill=apusTealLight, draw=apusTeal, dashed] (top12) {%
  \textbf{\color{apusTeal}Top 12 Layers (L28--L39)}\\
  {\scriptsize 9$\times$GDN + 3$\times$Global QSA \textperiodcentered{} 30 LoRA ($r{=}32/64$)}\\
  {\scriptsize \texttt{ContextVar} / Isolated Copy \textperiodcentered{} Off on Gen}
};
\node[box, minimum width=4.8cm, below=3.5mm of top12, fill=white, draw=apusNavy!65!white] (bot28) {%
  \textbf{\color{apusNavy}Frozen Lower Spine (L00--L27, 100\% Fixed)}\\
  {\scriptsize 21$\times$GDN + 7$\times$Global QSA (40L Total: 30+10)}\\
  {\scriptsize Sparse MoE: 256 Routed (Top-8) + 1 Shared}
};
\node[box, minimum width=4.8cm, below=3.5mm of bot28, fill=apusBlueLight, draw=apusBlue] (hasa) {%
  \textbf{\color{apusBlue}Sparse Memory Subsystem (HASA-2.0)}\\
  {\scriptsize \texttt{Mix-v6G-5G} (20.70M) on 10 Global Layers}\\
  {\scriptsize Native $\le 1\text{M}$ (RAM) / YaRN $10\times$ NVMe $\le 10.48\text{M}$}
};
\node[box, minimum width=4.8cm, below=3.5mm of hasa, fill=apusNavy!92!white, text=white, draw=apusNavy] (evcache) {%
  \textbf{Optional Sequence Cache \texttt{evidence\_kv}}\\
  {\scriptsize Readback On \textperiodcentered{} Full seq (native) / $\le 8{,}192$ (long)}
};

\node[box, minimum width=5.1cm, right=20mm of top12, yshift=4mm, fill=white, draw=apusSlate] (gen) {%
  \textbf{Generation Routes (\texttt{/v1/generate}, \texttt{/v1/memory})}\\
  {\scriptsize Unmodified LM Head $\to$ Autoregressive Decode}\\
  {\scriptsize (Decision Weights Inactive \textperiodcentered{} vLLM/SGLang Ready)}
};

\node[box, minimum width=5.1cm, below=5mm of gen, fill=apusTeal, text=white, draw=apusTeal] (dhead) {%
  \textbf{\texttt{\_DecisionHead} (64.12M, Shared Weights)}\\
  {\scriptsize Encode $(h, c, \text{task}, \text{order}): 2048 \to 1536$}\\
  {\scriptsize 2$\times$ Bidir Blocks (12H, SwiGLU 4224) $\to s_\tau$}
};

\node[box, minimum width=5.1cm, below=9mm of dhead, fill=white, draw=apusTeal, line width=1.1pt, dashed] (loop) {%
  \textbf{\color{apusTeal}\texttt{\_LatentLoop} (24.20M, 6 Slots $\times$ 1536)}\\
  {\scriptsize \textbf{1.} Write Cross-Attn (Slots $+ e_{\text{step}} \leftarrow S^{(t)}$)}\\
  {\scriptsize \textbf{2.} Optional Readback (Slots $\leftarrow$ \texttt{evidence\_kv})}\\
  {\scriptsize \textbf{3.} SwiGLU ($\text{ff}{=}1152$) \quad \textbf{4.} Zero-Init Read $\to X_{\text{anchor}}$}
};

\node[box, minimum width=5.1cm, below=4mm of loop, fill=apusTealLight, draw=apusTeal] (out) {%
  \textbf{\color{apusTeal}Normalized Option Probabilities ($T_1 \to T_2 \to T_3$)}\\
  {\scriptsize \texttt{Choice} (2--255) \textperiodcentered{} \texttt{Noul} (2) \textperiodcentered{} \texttt{Score} (2--10)}\\
  {\scriptsize \textbf{Zero Thinking Tokens} \textperiodcentered{} No $T_2/T_3$ Backbone Re-Run}
};

\begin{scope}[on background layer]
  \node[stage=apusSlate, fit=(in_txt)(in_img)(in_vid)(emb), inner ysep=13pt, yshift=3pt] (pan1) {};
  \node[stage=apusNavy, fit=(top12)(bot28)(hasa)(evcache), inner ysep=13pt, yshift=3pt] (pan2) {};
  \node[stage=apusTeal, fit=(dhead)(loop)(out), inner ysep=13pt, yshift=3pt] (pan3) {};
\end{scope}

\node[titletag=apusSlate] at ($(pan1.north west)+(2pt,-1.5pt)$) {1.\ MULTIMODAL INPUT};
\node[titletag=apusNavy]  at ($(pan2.north west)+(2pt,-1.5pt)$) {2.\ 35B-A3B BACKBONE (ENCODE ONCE)};
\node[titletag=apusTeal]  at ($(pan3.north west)+(2pt,-1.5pt)$) {3B.\ 64M DECISION HEAD + 24M LOOP (0 CoT)};

\draw[arr] (in_txt.east) -- ++(2.5mm,0) |- (emb.east);
\draw[arr] (in_img.east) -- ++(2.5mm,0) |- (emb.east);
\draw[arr] (in_vid.east) -- ++(2.5mm,0) |- (emb.east);
\draw[arr, line width=1.3pt] (emb.east) -- ++(5mm,0) |- (bot28.west);
\draw[arr] (bot28.north) -- (top12.south);
\draw[arrdash, <->] (hasa.north) -- (bot28.south);
\draw[arrdash] (hasa.west) -- ++(-3.5mm,0) |- (top12.west);
\draw[arrdash] (top12.east) -- ++(2.5mm,0) |- (evcache.east);
\draw[arr] (top12.east) -- ++(6mm,0) |- (gen.west);
\draw[arrteal] (top12.east) -- ++(10mm,0) |- (dhead.west);
\node[font=\sffamily\tiny\bfseries, text=apusTeal, fill=white, inner sep=1pt, align=center]
  at ($(top12.east)!0.54!(dhead.west) + (0, -3.5mm)$) {$h, c, \ell_{\text{base}}$};
\draw[arrdash] (evcache.east) -- ++(10mm,0) |- (loop.west);
\node[font=\sffamily\tiny\bfseries, text=apusBlue, fill=white, inner sep=1pt, align=center]
  at ($(evcache.east)!0.54!(loop.west) + (0, 2mm)$) {$E_{\text{sel}}$ KV\\[-1pt](Reflex4)};

\draw[arrteal] ([xshift=-1.3cm]dhead.south) -- node[left, font=\sffamily\tiny\bfseries, text=apusTeal]{state $S^{(t)}$} ([xshift=-1.3cm]loop.north);
\draw[arrteal] ([xshift=1.3cm]loop.north) -- node[right, font=\sffamily\tiny\bfseries, text=apusTeal]{$X_{\text{anchor}} + \Delta$} ([xshift=1.3cm]dhead.south);
\draw[arrteal] (dhead.east) -- ++(3.5mm,0) |- (out.east);

\end{tikzpicture}%
}
\caption{\textbf{APUS-Reflex4-10M Unified Foundation Architecture.} Structured decisions encode each input token once through the 40-layer \texttt{Qwen4-35B-A3B} spine (L00--L27: 21 GDN + 7 global QSA; L28--L39: 9 GDN + 3 global QSA)---via a singleton adapted pass in isolated-adapter/\texttt{native} routes or 4,096-token chunked prefill + cached suffix on \texttt{long}---and never re-encode the backbone on $T_2, T_3$, whereas generation routes use standard autoregressive decoding with decision weights inactive. Decoupled pathways separate 10M sparse memory (\texttt{HASA-2.0} / \texttt{Mix-v6G-5G}, companion report), top-12-layer surgical attention adaptation ($r{=}32$ in six-arm/E1; $r{=}64$ in \texttt{APUS-Reflex4-10M}), and zero-CoT latent refinement (64.12M bidirectional decision head + 24.20M 6-slot loop with optional \texttt{evidence\_kv}, full unpadded sequence on \texttt{native} and $\le 8{,}192$ tokens on \texttt{long}).}
\label{fig:architecture}
\end{figure}

By architectural design, \textbf{APUS-Reflex4-10M} decouples general-purpose language generation from structured multimodal decision-making and ultra-long memory over a shared frozen \texttt{Qwen4-35B-A3B}~\citep{qwen2026qwen4} hybrid MoE spine (\cref{fig:architecture}). Keeping \textbf{100\% of original backbone weights invariant} guarantees zero interference on open-ended generation while dedicating specialized neural pathways so that \textbf{each input token is encoded once per structured decision and passes $T_2, T_3$ never re-encode the backbone}:

\begin{itemize}[leftmargin=1.5em,itemsep=1.5pt]
  \item \textbf{Dedicated Multimodal Decision Pathway:} Request-scoped FP32 surgical attention adaptation~\citep{hu2022lora} on 30 projections in layers \texttt{L28}--\texttt{L39} (bypassed on generation via \texttt{ContextVar} in isolated-adapter mode, or materialized as dedicated native-decision projections in shard 33 of the unified snapshot) feeding a 64.12M-parameter bidirectional \texttt{\_DecisionHead} over text, single GUI screenshots, and 6-frame videos.
  \item \textbf{One-Pass Zero-CoT Latent Refinement:} A 24.20M-parameter 6-slot recurrent memory (\texttt{\_LatentLoop}) executing $T_1 \to T_2 \to T_3$ refinement inside the decision pathway with \textbf{zero thinking tokens}, optionally reading a one-time projected sequence cache (\texttt{evidence\_kv}, capped at 8,192 tokens on long documents).
  \item \textbf{10M-Scale Sparse Memory Subsystem:} Integrated support for our \textbf{HASA-2.0} sparse selector (\texttt{Mix-v6G-5G}) and \textbf{APUS-FlashKV} tiered NVMe storage engine across the 10 global attention layers, scaling tested single-H200 serving capacity to 10,485,760 tokens with 0\% backbone weight mutation. Full selector algorithms, kernels, and standalone benchmarks are presented in a companion technical report; here we specify the unified system contract, tested 8K--10M parity probes, and scope distinction between runtime capacity and multi-depth recall.
\end{itemize}

\subsection{Summary of Contributions}

\begin{enumerate}[leftmargin=1.6em,itemsep=1.5pt]
  \item \textbf{Unified Dual-Pathway Architecture and Self-Contained 33-Shard Delivery.} We unify text, GUI screenshots, and 6-frame video across typed \texttt{choice}, \texttt{noul}, and \texttt{score} contracts via a 101.88M-parameter decision pathway over frozen \texttt{Qwen4-35B-A3B}. Request-scoped bypass yields 16/16 identical decoded generation strings and \texttt{0.0} max probability delta on 32 frozen decision probes, while one 114.66~GB snapshot serves both high-concurrency vLLM/SGLang chat and unified 10M-scale decision/memory routes on a single H200.
  \item \textbf{Substantial Environment-Matched Decision and Calibration Gains.} On APUS Decision Benchmark V1 Dev ($n{=}5{,}400$), our 64M/$r{=}32$ six-arm baseline elevates accuracy from $51.44\% \to 56.00\%$ ($+4.56\pp$) and lifts 5-way counterfactual dual-state accuracy $2.19\times$ ($42 \to 92/900$), while \textbf{APUS-Reflex4-10M} ($r{=}64$, 100K Mix15) reaches \textbf{59.63\%} T3 ($+8.00\pp$ over matched Base $51.63\%$; NLL $2.596 \to 1.048$, surpassing a 5-fold CV temperature baseline at $1.215$ by $-0.167$ residual NLL).
  \item \textbf{APUS Decision Benchmark V1 and Versioned Model Lineage.} We introduce a 10,000-question, parent-disjoint multimodal decision benchmark (6,000 Dev + 4,000 sealed Confirm items) paired with same-GPU control swapping and parent-clustered bootstrap CIs, tracking every architectural milestone explicitly (\cref{tab:lineage}) without metric conflation.
  \item \textbf{Systematic Scaling Laws and Systems Forensics.} Across 800,000 controlled training exposures and subsequent refinement runs, we establish why the 64M decision head outperforms 128M, prove empirically why weight isolation is essential for generation invariance, characterize fast single-pass convergence within the anytime-depth decision pathway, and resolve hybrid DeltaNet/QSA MoE numerical drift.
\end{enumerate}

\section{Problem Formulation and Unified Decision Contract}
\label{sec:formulation}

\subsection{Explicit Dual-Entry Serving Contract}

APUS-Reflex4-10M serves strictly separated generation and decision routes over one frozen backbone weight snapshot $\Theta_{\text{base}}$:

\begin{itemize}[leftmargin=1.5em,itemsep=2.5pt]
  \item \textbf{Generation Routes (\texttt{/v1/generate} and \texttt{/v1/memory}):} Standard short-context generation (\texttt{/v1/generate}, or standalone vLLM/SGLang chat serving) executes the unmodified frozen backbone $\Theta_{\text{base}}$ with all decision parameters inactive. Long-document generation (\texttt{/v1/memory}) pairs the same unmodified backbone with the companion \texttt{Mix-v6G-5G} selector up to a tested 10,485,760-token total context window (prompt template plus reserved output tokens).
  \item \textbf{Structured Decision Route (\texttt{/v1/decisions}):} Given a text-serialized context state $S$ (optionally accompanied by 1 GUI screenshot or 6 ordered RGB video frames on \texttt{route=native}, or a long text document on \texttt{route=long}), a question $q$ of type $\tau \in \{\text{choice}, \text{noul}, \text{score}\}$, a candidate set $O = \{(k_0, d_0), \dots, (k_{K-1}, d_{K-1})\}$ indexed by stable semantic identifiers $k_j$, and an optional integer depth $D \in \{1, 2, 3\}$ (defaulting to $D{=}3$ when omitted; adaptive depth thresholding is studied only as an offline replay policy and the live API rejects \texttt{depth=auto}), the service returns the pre-head readout distribution alongside normalized softmax option probability distributions $p^{(t)} \in \Delta^{K-1}$ for $t \in \{1, \dots, D\}$ without autoregressive token decoding (empirical calibration error is evaluated separately on benchmark splits).
\end{itemize}

\subsection{Typed Probabilistic Contracts and Metrics}

\begin{enumerate}[leftmargin=1.6em,itemsep=3pt]
  \item \textbf{Choice ($\tau = \text{choice},\; 2 \le K \le 255$):} Unordered discrete selection over arbitrary candidate sets (e.g., routing queues, tool calls, multi-hop rules, GUI targets). With $h$ fixed and simultaneously permuting candidate representations $c$, corresponding pre-head logits $\ell_{\text{base}}$, and validity masks $m$, \texttt{\_DecisionHead} satisfies \emph{head-level conditional permutation equivariance} by zeroing ordinal embeddings; full end-to-end prompt reordering still alters causal positions and option codes inside the autoregressive backbone and must be audited empirically via swap tests.
  \item \textbf{Noul ($\tau = \text{noul},\; K = 2$):} Binary truth judgment strictly ordered as $[\text{false}, \text{true}]$, evaluated by accuracy, NLL, AUROC, and Brier score.
  \item \textbf{Score ($\tau = \text{score},\; 2 \le K \le 10$):} Ordinal grading over levels $0, \dots, K-1$ (e.g., 5-level human helpfulness/correctness). The service returns the full probability vector $p$ (from which clients may compute the derived expected scalar $\hat{y} = \sum_{j=0}^{K-1} j \cdot p_j$), evaluated by exact accuracy, NLL, and the Ranked Probability Score (RPS)~\citep{epstein1969rps}:
  \begin{equation}
    \mathrm{RPS}(p, y) = \frac{1}{K - 1} \sum_{m=0}^{K-2} \left( \sum_{j=0}^{m} p_j - \I[y \le m] \right)^2,
    \label{eq:rps}
  \end{equation}
  where $y \in \{0,\dots,K-1\}$ is the 0-based gold index (during training, $\I[y \le m]$ generalizes to the cumulative distribution $\sum_{j=0}^{m} \tilde{y}_j$ of the target distribution $\tilde{y}$).
  \item \textbf{Counterfactual Dual-State Accuracy (Dual-CF):} Independently of binary \texttt{noul}, APUS Decision Benchmark V1 includes 900 paired factual/counterfactual 5-way \texttt{choice} scenes on Dev (450 multi-hop + 450 loop), where the two minimally edited states have different gold options. Dual-CF requires both states to be answered correctly simultaneously:
  \begin{equation}
    \mathrm{DualCF} = \frac{1}{900} \sum_{i=1}^{900} \I\!\big[\hat{y}_i^{\,f} = y_i^{\,f}\big]\, \I\!\big[\hat{y}_i^{\,cf} = y_i^{\,cf}\big].
    \label{eq:dualcf}
  \end{equation}
  For 5-way choices, uniform independent guessing yields $0.2^2 = 4.00\%$ Dual-CF; absolute scores should be interpreted relative to this reference.
\end{enumerate}

\subsection{Label-Blind Serialization and Singleton Forward Discipline}

Model-visible request payloads are schema-restricted to \texttt{\{id, kind, state, question, options, option\_ids[, frames]\}}; gold labels, teacher distributions, and provenance keys are kept out of the prompt serializer. Because preflight parity checks on the hybrid backbone detected padding-sensitive numerical drift---specifically, right-padded \texttt{batch=16} altered 3/16 probe selections during Stage-1 M1 feature extraction, and \texttt{batch=4} triggered hidden-state drift during Fusion preflight (\cref{sec:forensics})---all formal fusion training runs (paired with exact 8-question gradient accumulation) and all benchmark evaluations enforce \textbf{singleton forward passes (\texttt{microbatch=1})}.

\section{Model Architecture}
\label{sec:architecture}

\subsection{Frozen Hybrid MoE Backbone (\texttt{Qwen4-35B-A3B})}

APUS-Reflex4-10M builds upon a checksum-pinned snapshot of \texttt{Qwen4-35B-A3B} (revision \texttt{c93e56b8}, 40 language layers, hidden dimension $d_{\text{model}} = 2{,}048$, vocabulary $248{,}320$)~\citep{qwen2026qwen4}. In the upstream model specification, 35B denotes language backbone parameters and A3B denotes active parameters per token; the complete 33-shard delivery snapshot stores ${\approx}57.24\text{B}$ tensor elements including vocabulary tables, ${\approx}20\text{B}$ per-layer n-gram embeddings (PLE, configured at \texttt{ple\_layer\_ids=[2]}, $41.003$~GB), ${\approx}0.859\text{B}$ dedicated BF16 multi-token prediction (MTP) elements (single MTP layer, \texttt{mtp\_use\_dedicated\_embeddings=false}, $1.717$~GB), and the 27-layer ViT vision tower ($0.893$~GB). Each 4-layer block pairs \textbf{3 Gated DeltaNet (GDN)} linear-attention layers~\citep{yang2025gateddeltanet} with \textbf{1 global QSA layer} (16 query heads, $n_{\text{kv}} = 2$ KV heads of dimension $d_h = 256$, plus a native sparse indexer), yielding 30 GDN layers and 10 global layers at 0-based indices $\mathcal{G} = \{3, 7, 11, 15, 19, 23, 27, 31, 35, 39\}$. Feed-forward blocks use sparse SwiGLU MoE with 256 routed experts (top-8 active per token, intermediate width 512) plus 1 shared expert.

Visual inputs (1 screenshot or 6 ordered RGB frames) pass through \texttt{Qwen2VLImageProcessorPil} with geometry checks against \texttt{vision\_config} and local multi-dimensional RoPE (\texttt{get\_rope\_index}). Decision requests compute local position indices without mutating the backbone's shared \texttt{rope\_deltas}, isolating interleaved generation and decision traffic.

\subsection{Long-Context Sparse Memory Subsystem (\texttt{HASA-2.0} + \texttt{APUS-FlashKV})}
\label{sec:hasa_flashkv}

To scale unified serving to multi-million-token horizons while keeping backbone weights invariant, APUS-Reflex4-10M integrates our sparse-memory subsystem (\textbf{HASA-2.0} + \textbf{APUS-FlashKV}, detailed in a companion technical report) across the 10 global layers $\mathcal{G}$. Three system contracts govern unified execution inside APUS-Reflex4-10M:
\begin{enumerate}[leftmargin=1.6em,itemsep=1.5pt]
  \item \textbf{Selector, RoPE, and Runtime Envelope:} The unified delivery service mounts \texttt{Mix-v6G-5G} (20,698,784 selector parameters; rank 256 on layers 3 and 7, rank 64 on the other 8 global layers) alongside the unmodified backbone, operating with \textbf{4,096-token prefill chunks} and a \textbf{512-token sparse remote-attention window} in our H200 compatibility suite. For \texttt{/v1/memory}, RoPE mode is governed by the sum of templated input tokens plus reserved output tokens: totals up to 1,048,576 use native RoPE in RAM, while totals above 1M up to the tested 10,485,760-token context capacity switch to YaRN $10\times$~\citep{peng2024yarn} and tiered NVMe KV storage. (A separate 15,280,800-parameter uniform-$r{=}64$ selector, \texttt{M-v6G Flash}, was used in historical NVMe component evaluations and is not conflated with \texttt{Mix-v6G-5G}.)
  \item \textbf{Long-Document Decision Evidence Window:} On \texttt{route=long}, the formatted document, question, and options fit within 10,485,760 tokens (encoded via 4,096-token chunked prefill over the unmodified backbone + \texttt{Mix-v6G-5G}, followed by per-token encoding of the $\le 512$-token decision suffix against the cached prefix), and the read-only refinement evidence tensor $E_{\text{sel}}$ is capped at \textbf{8,192 tokens} (selected prefix hidden states concatenated with the decision suffix). Without this selection window, projecting all 10.48M states into FP32 1,536-dim K/V would require ${\approx}120$~GiB for the evidence cache alone.
  \item \textbf{Evaluation Scope:} In this report, 10M denotes a \emph{tested context capacity and runtime-isolation envelope}, distinct from verified multi-depth recall or 10M decision accuracy (scoped under follow-up study \textbf{F3}, \cref{tab:followup_roadmap}).
\end{enumerate}

\subsection{Capability Axis: Request-Scoped Surgical LoRA and Bidirectional Decision Head}

\subsubsection{Request-Scoped Surgical LoRA (\texttt{L28}--\texttt{L39})}
Embeddings, the 27L ViT, all MoE experts/routers, the LM head, and layers \texttt{L00}--\texttt{L27} remain 100\% frozen. Request-scoped FP32 LoRA deltas are attached strictly to \textbf{30 attention projections in the top 12 language layers (\texttt{L28}--\texttt{L39})}: 9 GDN layers (\texttt{linear\_attn.in\_proj\_qkv}, \texttt{out\_proj}) and 3 global QSA layers (\texttt{self\_attn.q\_proj}, \texttt{k\_proj}, \texttt{v\_proj}, \texttt{o\_proj}), totaling $211{,}968 \times r$ parameters ($6{,}782{,}976$ at $r{=}32$; $13{,}565{,}952$ at $r{=}64$; full breakdown in \cref{app:lora}). With scaling $\alpha = 2r$ (so $\alpha/r = 2$), each hook computes in FP32 and casts back to the base activation dtype:
\begin{equation}
  \Delta(x) = \mathrm{cast}_{\text{out}}\!\Big(2 \cdot B\!\big(A\!\big(\mathrm{Dropout}_{0.05}(x_{\text{fp32}})\big)\big)\Big), \qquad B_{\text{init}} = \mathbf{0},
  \label{eq:lora}
\end{equation}
with dropout disabled at inference. In isolated-adapter mode, hooks are gated by a Python \texttt{ContextVar} and return \texttt{None} outside \texttt{with adapters.enabled():}, physically bypassing decision weights on generation. (In the self-contained 33-shard delivery snapshot, the native-decision route stores precomputed BF16 copies of these 30 adapted projections in shard 33---308,281,344 tensor elements---leaving all original backbone tensors intact for generation and long-context routes; see \cref{sec:forensics} for merge-precision tradeoffs.)

\subsubsection{Shared Bidirectional \texttt{\_DecisionHead}}
Depending on execution path, backbone states are extracted via: (a) a singleton adapter-active forward pass in isolated-adapter training/evaluation mode; (b) isolated BF16 adapted projections on \texttt{route=native} in the unified delivery snapshot; or (c) unmodified backbone + \texttt{Mix-v6G-5G} chunked prefill plus cached suffix encoding on \texttt{route=long}. In every path, each input token is encoded once before extracting the hidden state $h \in \R^{2048}$ at the assistant answer-boundary token, mean-pooled candidate representations $c_j = |I_j|^{-1}\sum_{i\in I_j} H_i \in \R^{2048}$ over each option's description span $I_j$ (falling back to the option-ID span when descriptions are absent) for 0-based $j \in \{0, \dots, K-1\}$, and pre-head readout logits $\ell_{\text{base}} = W_{\text{codes}} h \in \R^K$ (note: in adapter-active training, $\ell_{\text{base}}$ carries gradients into the \texttt{L28}--\texttt{L39} LoRA adapters and is distinct from adapter-disabled frozen-base control logits). \texttt{\_DecisionHead} projects $(h, c)$ into $d = 1{,}536$:
\begin{align}
  \tilde{c}_j &= \mathrm{Enc}_c(c_j) + \I[\tau \neq \text{choice}] \cdot \left(\frac{2j}{K-1} - 1\right) e_{\text{order}}, \qquad j \in \{0,\dots,K-1\}, \label{eq:cand_enc} \\
  X_{\text{anchor}} &= \big[\mathrm{Enc}_q(h);\; \tilde{c}_0;\; \dots;\; \tilde{c}_{K-1}\big] + e_{\text{task}}(\tau), \label{eq:anchor}
\end{align}
accompanied by boolean valid-token mask $m \in \{0,1\}^{K+1}$ (with $m_0{=}1$ for the query token and $m_{j+1}{=}1$ for valid options). Zeroing $e_{\text{order}}$ on \texttt{choice} yields head-level conditional permutation equivariance when $h$ is fixed and $(c, \ell_{\text{base}}, m)$ are permuted together, while encoding symmetric $[-1, 1]$ order on \texttt{noul} and \texttt{score}. The masked $(K{+}1)$-token sequence passes through $N_b$ pre-norm bidirectional Transformer blocks ($N_b{=}2$, 12 heads, $d_h{=}128$, SwiGLU $d_{\text{ff}}{=}4{,}224$ for the \textbf{64M head}; $N_b{=}4$, $d_{\text{ff}}{=}4{,}544$ for the \textbf{128M head}), producing interaction states $S = \RMSNorm_{\text{head}}(\mathrm{Blocks}(X, m))$ and FP32 scores:
\begin{equation}
  s_\tau = \exp\!\big(\clamp(\alpha_\tau, -4, 4)\big) \cdot \ell_{\text{base}} + \Delta_\tau(S_{1:K}),
  \label{eq:score_readout}
\end{equation}
with invalid padded option slots masked to $-\infty$.

\subsection{Reasoning-Depth Axis: One-Pass Zero-CoT Latent Loop}
\label{sec:latent_loop}

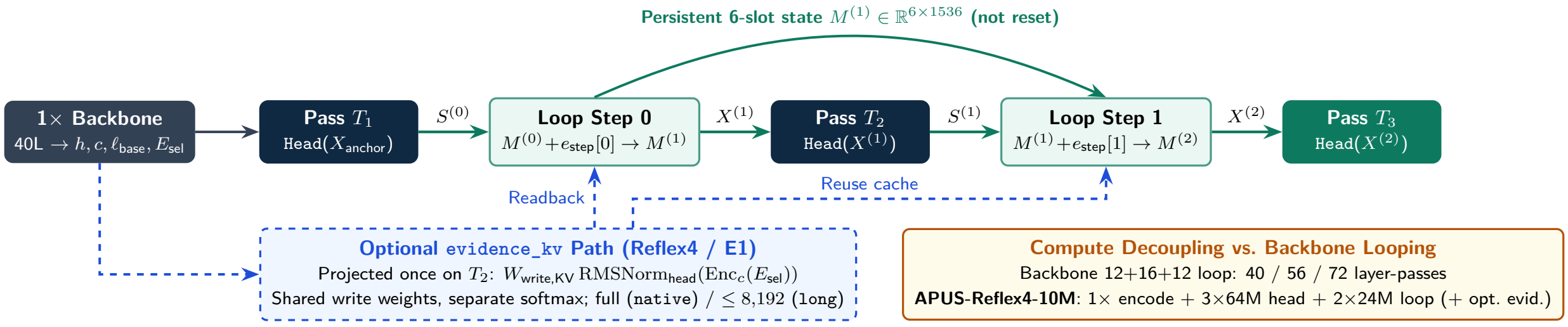
\begin{figure}[t]
\centering
\resizebox{0.98\textwidth}{!}{%
\begin{tikzpicture}[
  font=\sffamily\footnotesize,
  >=Stealth,
  node distance=5mm and 7mm,
  op/.style={
    rectangle, rounded corners=3pt, draw=apusTeal!75!white, fill=white,
    line width=0.9pt, align=center, minimum height=1.05cm, inner sep=5pt
  },
  passbox/.style={
    rectangle, rounded corners=3.5pt, draw=apusNavy, fill=apusNavy, text=white,
    line width=0.9pt, align=center, minimum width=2.45cm, minimum height=0.85cm, inner sep=4pt
  },
  arr/.style={->, line width=1.1pt, draw=apusSlate},
  arrg/.style={->, line width=1.2pt, draw=apusTeal},
  arrb/.style={->, line width=1.1pt, dashed, draw=apusBlue}
]

\node[passbox, fill=apusSlate, draw=apusSlate] (bb) {\textbf{1$\times$ Backbone}\\{\scriptsize 40L $\to h, c, \ell_{\text{base}}, E_{\text{sel}}$}};
\node[passbox, right=10mm of bb] (t1) {\textbf{Pass $T_1$}\\{\scriptsize \texttt{Head}($X_{\text{anchor}}$)}};
\node[op, right=11mm of t1, fill=apusTealLight] (l1) {\textbf{Loop Step 0}\\{\scriptsize $M^{(0)}\!+\!e_{\text{step}}[0] \to M^{(1)}$}};
\node[passbox, right=11mm of l1] (t2) {\textbf{Pass $T_2$}\\{\scriptsize \texttt{Head}($X^{(1)}$)}};
\node[op, right=11mm of t2, fill=apusTealLight] (l2) {\textbf{Loop Step 1}\\{\scriptsize $M^{(1)}\!+\!e_{\text{step}}[1] \to M^{(2)}$}};
\node[passbox, right=11mm of l2, fill=apusTeal, draw=apusTeal] (t3) {\textbf{Pass $T_3$}\\{\scriptsize \texttt{Head}($X^{(2)}$)}};

\draw[arr] (bb) -- (t1);
\draw[arrg] (t1) -- node[above, font=\sffamily\scriptsize]{$S^{(0)}$} (l1);
\draw[arrg] (l1) -- node[above, font=\sffamily\scriptsize]{$X^{(1)}$} (t2);
\draw[arrg] (t2) -- node[above, font=\sffamily\scriptsize]{$S^{(1)}$} (l2);
\draw[arrg] (l2) -- node[above, font=\sffamily\scriptsize]{$X^{(2)}$} (t3);

\node[op, below=10mm of t1.south west, anchor=north west, draw=apusBlue, fill=apusBlueLight, dashed] (evproj) {%
  \textbf{\color{apusBlue}Optional \texttt{evidence\_kv} Path (Reflex4 / E1)}\\
  {\scriptsize Projected once on $T_2$: $W_{\text{write,KV}}\RMSNorm_{\text{head}}(\mathrm{Enc}_c(E_{\text{sel}}))$}\\
  {\scriptsize Shared write weights, separate softmax; full (\texttt{native}) / $\le 8{,}192$ (\texttt{long})}
};

\node[op, right=7mm of evproj, draw=apusAmber, fill=apusAmberLight] (costcmp) {%
  \textbf{\color{apusAmber}Compute Decoupling vs.\ Backbone Looping}\\
  {\scriptsize Backbone 12+16+12 loop: 40 / 56 / 72 layer-passes}\\
  {\scriptsize \textbf{APUS-Reflex4-10M}: 1$\times$ encode + 3$\times$64M head + 2$\times$24M loop (+ opt.\ evid.)}
};

\draw[arrb] (bb.south) |- (evproj.west);
\draw[arrb] (evproj.north -| l1.south) -- node[left, font=\sffamily\scriptsize, text=apusBlue]{Readback} (l1.south);
\draw[arrb] ([xshift=6mm]evproj.north -| l1.south) -- ++(0,4.5mm) -| node[pos=0.25, above, font=\sffamily\scriptsize, text=apusBlue]{Reuse cache} (l2.south);

\draw[->, line width=1.1pt, draw=apusTeal, bend left=24]
  (l1.north) to node[above, font=\sffamily\scriptsize\bfseries, text=apusTeal]{Persistent 6-slot state $M^{(1)} \in \R^{6\times 1536}$ (not reset)} (l2.north);

\end{tikzpicture}%
}
\caption{\textbf{Unrolled execution of One-Pass Backbone + Zero-CoT Latent Loop.} Backbone features $(h, c, \ell_{\text{base}})$ are extracted once. Six-Arm runs (A--F) use the compressed loop without the dashed blue branch. In \texttt{APUS-Reflex4-10M} and E1, entering Pass~$T_2$ triggers a single projection of selected sequence states $E_{\text{sel}}$ (capped at 8,192 tokens on long documents) using shared $\mathrm{Enc}_c$, $\RMSNorm_{\text{head}}$, and write K/V projections, read via independent softmax across $T_2, T_3$.}
\label{fig:loop_flow}
\end{figure}

Rather than re-executing expensive middle backbone layers across passes (40/56/72 layer-passes), APUS-Reflex4-10M encodes each input token once and iterates $T_1 \to T_2 \to T_3$ strictly inside a 24.20M-parameter 6-slot \texttt{\_LatentLoop} ($M_{\text{init}} \in \R^{6\times 1536}$, step embeddings $e_{\text{step}} \in \R^{2\times 1536}$, 12 heads, $d_h{=}128$; \cref{fig:loop_flow}), never re-encoding the 35B backbone on $T_2$ or $T_3$.

Starting from $X^{(0)} = X_{\text{anchor}}$ and $M^{(0)} = M_{\text{init}}$, each pass $t \in \{0,\dots,D-1\}$ evaluates $(s^{(t)}, S^{(t)}) = \mathrm{Head}(X^{(t)}, \ell_{\text{base}}, \tau, m)$. For $t + 1 < D$, the loop executes:
\begin{align}
  M' &= M^{(t)} + \CrossAttn_{\text{write}}\!\Big(\RMSNorm_{\text{write}}\!\big(M^{(t)} + e_{\text{step}}[t]\big),\; S^{(t)},\; m\Big), \label{eq:loop_write} \\
  M'' &= M' + \CrossAttn_{\text{write}}\!\Big(\RMSNorm_{\text{write}}(M'),\; (K_E, V_E)\Big) \quad \text{(optional readback)}, \label{eq:loop_evid} \\
  M^{(t+1)} &= M'' + W_2\!\Big(\mathrm{SiLU}\!\big(W_g \RMSNorm_{\text{ff}}(M'')\big) \odot W_u \RMSNorm_{\text{ff}}(M'')\Big), \label{eq:loop_ff} \\
  X^{(t+1)} &= X_{\text{anchor}} + \CrossAttn_{\text{read}}\!\Big(S^{(t)},\; \RMSNorm_{\text{read}}\!\big(M^{(t+1)}\big)\Big), \label{eq:loop_read}
\end{align}
where $W_g, W_u \in \R^{1152 \times 1536}$, $W_2 \in \R^{1536 \times 1152}$, and in \texttt{APUS-Reflex4-10M} (and E1) the cached evidence keys and values are computed \emph{once} on entering $T_2$ by reusing $\mathrm{Enc}_c$, $\RMSNorm_{\text{head}}$, and the write K/V projections:
\begin{equation}
  (K_E, V_E) = W_{\text{write,KV}}\,\RMSNorm_{\text{head}}\!\big(\mathrm{Enc}_c(E_{\text{sel}})\big),
  \label{eq:evid_proj}
\end{equation}
with $E_{\text{sel}} \in \R^{S_{\text{ev}}\times 2048}$ equal to the full unpadded sequence on native requests and capped at $S_{\text{ev}} \le 8{,}192$ tokens on long-document requests. Three structural properties apply: (i) \textbf{Shared Projections, Separate Softmax:} \cref{eq:loop_evid} shares \texttt{write} Q/K/V/O projections and \texttt{write\_norm} with \cref{eq:loop_write} while keeping an independent softmax over $(K_E, V_E)$ so $S_{\text{ev}} \gg K$ cannot dilute candidate attention; (ii) \textbf{Identity Initialization:} setting \texttt{read.out.weight} $= \mathbf{0}$ ensures $X^{(1)} = X_{\text{anchor}}$ at step 0; the first backward pass computes non-zero gradients on \texttt{read.out.weight} (while upstream slot gradients are zero by the chain rule), and once the optimizer step (\texttt{opt.step()}) updates \texttt{read.out.weight} after gradient accumulation, subsequent passes propagate asymmetric updates into all 6 independently initialized slots; and (iii) \textbf{Anytime-Depth Serving Interface:} sharing \texttt{\_DecisionHead} across $T_1, T_2, T_3$ allows callers to select \texttt{depth} $\in \{1, 2, 3\}$ over a single backbone forward pass without re-encoding (\cref{sec:analysis} analyzes convergence across passes).

\subsubsection{Multi-Pass Training Objectives (Six-Arm Baseline vs.\ Release Refinement)}
All passes share \texttt{\_DecisionHead} weights. Define $P^{(t)} = \mathrm{softmax}(s^{(t)})$ and the per-pass \texttt{DistillRPSLoss} implemented in our customized \texttt{ms-swift} training framework~\citep{zhao2024msswift}:
\begin{equation}
  \mathcal{L}_t = -\sum_{j=0}^{K-1} \tilde{y}_j \log P_j^{(t)}
  + \frac{0.5\,\I[\tau = \text{score}]}{K - 1} \sum_{m=0}^{K-2} \left( \sum_{j=0}^{m} \big(P_j^{(t)} - \tilde{y}_j\big) \right)^2,
  \label{eq:drps}
\end{equation}
where $\tilde{y} = (1-w)e_{y^*} + w p_{\text{teacher}}$ ($w \in \{0, 0.20\}$) when a teacher distribution is provided, \texttt{teacher\_stable} is not false, and teacher argmax uniquely matches $y^*$ (otherwise $\tilde{y} = e_{y^*}$; malformed teacher arrays with invalid shape, non-finite entries, or broken normalization raise a validation error rather than silently falling back). For the six-arm fusion matrix (Arms~A--F) and E1, the total loss implements \emph{forward} KL anchoring from the detached $T_1$ distribution to $T_3$ (\texttt{F.kl\_div(log\_softmax(s2), sg(P0))}):
\begin{equation}
  \mathcal{L}_{\text{fusion}} = 0.4\,\mathcal{L}_0 + 0.2\,\mathcal{L}_1 + 0.4\,\mathcal{L}_2
  + 0.2\,\I_{\text{stable}}\,\DKL\!\Big(\sg\!\big(P^{(0)}\big) \,\Big\|\, P^{(2)}\Big),
  \label{eq:objective}
\end{equation}
where $\I_{\text{stable}} = \I\big[\arg\max P^{(0)} = y^* \;\land\; (P^{(0)}_{(1)} - P^{(0)}_{(2)} \ge 0.20)\big]$. For our released \textbf{APUS-Reflex4-10M} (100K hard-gold training, $w{=}0$), letting $\hat{y}_1 = \arg\max_j P_j^{(0)}$ and $p_{t,y^*} = P^{(t-1)}_{y^*}$, we add an explicit error-refinement and non-regression penalty:
\begin{equation}
  \mathcal{L}_{\text{refine}} = \mathcal{L}_{\text{fusion}}
  + \I[\hat{y}_1 \neq y^*]\big(0.2\,\mathcal{L}_1 + 0.4\,\mathcal{L}_2\big)
  + 0.1\!\left[\big(\sg(p_{1,y^*}) - p_{2,y^*}\big)_+ + \big(\sg(p_{2,y^*}) - p_{3,y^*}\big)_+\right],
  \label{eq:refine_obj}
\end{equation}
where $(z)_+ = \max(z, 0)$, doubling late-pass supervision on $T_1$ errors while penalizing gold-probability drops across passes.

\subsection{Exact Parameter Accounting}

\Cref{tab:params} enumerates exact \texttt{numel()} counts for each modular component across our versioned configurations, keeping decision pathway variants, long-context sparse selectors, and shard-33 deployment copies strictly separated.

\begin{table}[t]
\centering
\scriptsize
\setlength{\tabcolsep}{4.5pt}
\caption{\textbf{Modular Parameter Accounting of APUS-Reflex4-10M} (exact \texttt{numel()} counts from module implementations and release manifests). Decision pathway configurations and sparse memory selectors are itemized separately across versioned configurations.}
\label{tab:params}
\begin{tabularx}{\textwidth}{l L r c}
\toprule
\textbf{Module / Variant} & \textbf{Scope \& Configuration} & \textbf{Params} & \textbf{Active on Gen?} \\
\midrule
Frozen Backbone & \texttt{Qwen4-35B-A3B} (35B / A3B active; ${\approx}57.24\text{B}$ full snapshot) & $0$ trainable & Yes (Unmodified) \\
\textbf{Surgical LoRA} ($r{=}32$ / $64$) & \texttt{L28}--\texttt{L39}, 30 Attn Projections ($r{=}16$: 3,391,488 theoretical) & $6{,}782{,}976$ / $13{,}565{,}952$ & \textbf{No} (Bypassed) \\
\textbf{\texttt{\_DecisionHead}} (64M / 128M) & 2L (\texttt{ff=4224}) / 4L (\texttt{ff=4544}), \texttt{dim=1536}, 12H & $64{,}116{,}739$ / $127{,}823{,}875$ & \textbf{No} \\
\textbf{\texttt{\_LatentLoop}} (6-Slot) & 6 slots $\times$ 1536, \texttt{loop\_ff=1152}, 2 step emb & $24{,}199{,}680$ & \textbf{No} \\
\midrule
Decision Pathway (64M / $r{=}32$) & Six-Arm A--D \& E1 configuration & $95{,}099{,}395$ & \textbf{0 on Gen} \\
\rowcolor{apusRowHi}
\textbf{Decision Pathway (64M / $r{=}64$)} & \textbf{APUS-Reflex4-10M} release configuration & $\mathbf{101{,}882{,}371}$ & \textbf{0 on Gen} \\
Decision Pathway (128M / $r{=}32$) & Six-Arm E--F scaling study & $158{,}806{,}531$ & \textbf{0 on Gen} \\
\midrule
Sparse Selector \texttt{Mix-v6G-5G} & 10 global layers (L3, L7 $r{=}256$; 8 layers $r{=}64$; unified service) & $20{,}698{,}784$ & \texttt{/v1/memory} only \\
Sparse Selector \texttt{M-v6G Flash} & 10 global layers (uniform $r{=}64$; historical NVMe runs) & $15{,}280{,}800$ & Not in unified srv \\
Bundled Native-Dec.\ Copy & Precomputed BF16 adapted copies of 30 projections (shard 33) & $308{,}281{,}344$ & \textbf{No} (\texttt{native} dec.) \\
\bottomrule
\end{tabularx}
\end{table}

\section{Data Engine and APUS Decision Benchmark V1}
\label{sec:data_benchmark}

\subsection{Progressive Multimodal Data Curriculum and Provenance Discipline}

Training corpora were built in SHA-256 verified stages with \textbf{parent-scene clustering prior to split assignment}. Strict byte-level prefix nesting holds across the four verified Fusion pools (\texttt{50K $\subset$ 100K $\subset$ 200K $\subset$ 500K}); earlier Stage-2 (\texttt{2.5K $\to$ 10K}) and pilot-to-50K pools were reshuffled, and per-epoch training iterates over a deterministic shuffled order rather than raw prefix order:

\begin{enumerate}[leftmargin=1.6em,itemsep=2.5pt]
  \item \textbf{Stage 1 (10K Text Calibration Baseline):} 10,000 text questions (70\% \texttt{choice}, 22\% \texttt{noul}, 8\% \texttt{score}) spanning multi-choice transfer, deduplicated counterfactual clusters, and multi-hop ledger rules.
  \item \textbf{Stage 2 (2.5K $\to$ 10K Multimodal Mix Curriculum):} Five-arm modality-mix study (\texttt{V0} 100/0/0 through \texttt{V4} 80/10/10 text/image/video) followed by 10K scaling (7,858 unique parents) with equal-exposure comparisons ($2.5\text{K} \times 12\text{ epochs}$, 948 steps vs.\ $10\text{K} \times 3\text{ epochs}$, 939 steps; both 30,000 exposures).
  \item \textbf{Stage 3 (Prefix-Nested 50K / 100K / 200K Fusion Pools):} Strictly byte-prefix-nested splits preserving 80\% text / 10\% image / 10\% video and 70/22/8 task ratios. The 200K pool spans 181,207 unique parents and 28,772 visual assets (20K Aguvis/WaveUI screenshots; 20K CLEVRER~\citep{yi2020clevrer} questions recycled over 8,772 synthetic clips). Selective cross-architecture teacher probabilities (\texttt{DJ600}) are eligible on 18,862 rows (37.7\%) in 50K and 36,036 rows in 100K (36.0\%) and 200K (18.0\%).
  \item \textbf{Stage 4A (Mix15-100K Rule-Recomputation Pool for Release Training):} 100,000 hard-gold questions (75,992 unique parents: 78K text incorporating 15,000 rule-recomputation replacements and 11,320 trio groups, 12K single images, 10K 6-frame videos; no teacher distillation), used to train the released \textbf{APUS-Reflex4-10M} model.
  \item \textbf{Stage 4B (500K Mixed Corpus with Expanded Real-World Visual Coverage):} Preserves the exact 200K prefix (retaining its 20K synthetic CLEVRER questions) and appends 300K disjoint parents (481,207 total parents, 88,772 media assets): (a) +240K text (classification, evidence QA, HelpSteer ratings, and 22K dual-solver verified billing/scheduling/bundling rules); (b) +30K real GUI screenshots (Aguvis, WaveUI, and 18,178 RICO-ScreenQA~\citep{hsiao2022screenqa} localization MCQs deduplicated via exact RGB hashes and 63-bit grayscale DCT perceptual hashes at Hamming distance $\le 3$); and (c) +30K videos (20,000 real-world robotic manipulation trajectories from BridgeData~V2~\citep{walke2023bridgedatav2} curated from 61,529 views / 30,502 trajectories with 384-bit 6-frame temporal dHash $\le 16$ deduplication, plus 10,000 procedural 4-track videos independently verified by pre-render trajectory and post-JPEG pixel solvers; thus 30K of the 50K total video questions remain synthetic).
\end{enumerate}

\subsection{APUS Decision Benchmark V1}

To evaluate unified decision models on parent-disjoint multimodal tasks, we constructed \textbf{APUS Decision Benchmark V1}: \textbf{10,000 questions} drawn from \textbf{8,500 disjoint parent scenes} (10,500 JPEG frames), partitioned by parent into \textbf{6,000 exploratory Dev} items (5,400 decision + 600 short generation) used for iterative model selection and \textbf{4,000 Confirm} items kept sealed for follow-up blind evaluation (\textbf{F4}; \cref{tab:benchmark_v1}).

\paragraph{Overlap Audits vs.\ Prospective Exclusion.}
Because Benchmark V1 was finalized concurrently with the six-arm runs, earlier Stage-1--3 pools (50K--200K) underwent \emph{retrospective overlap audits} against V1, whereas the 500K mixed corpus and subsequent pools applied the \emph{prospective} V1 exclusion manifest prior to training. Following the benchmark card's transparency caveats, we note three explicit boundaries rather than claiming absolute zero leakage: (i) unlabeled inputs and answer keys reside in separate paths of the same private repository (organizational separation, not cryptographic access control); (ii) upstream \texttt{Qwen4-35B-A3B} pretraining data is not audited; and (iii) exact/parent-key exclusion cannot guarantee elimination of every cross-source semantic near-duplicate.

\begin{table}[t]
\centering
\footnotesize
\setlength{\tabcolsep}{5pt}
\caption{\textbf{APUS Decision Benchmark V1 Specification.} All 10,000 prompts passed CPU preflight with the exact \texttt{Qwen4} tokenizer and image processor (max length 3,959 tokens). Dev is exploratory for model selection; Confirm remains sealed for single-shot follow-up evaluation (\textbf{F4}).}
\label{tab:benchmark_v1}
\begin{tabularx}{\textwidth}{l r r L}
\toprule
\textbf{Task Family} & \textbf{Dev ($n$)} & \textbf{Confirm ($n$)} & \textbf{Sources \& Verification Protocol} \\
\midrule
DJ600 Text Transfer & 1,200 & 800 & Social IQA, CaseHOLD, AQuA-RAT, SciQ, BoolQ val splits (native gold) \\
Multi-Hop Rules & 900 & 600 & Table lookup, override precedence, weighted voting (450 5-way Dual-CF pairs) \\
Latent-Loop Counterfactuals & 900 & 600 & Tail-VOID invalidation, chained ledger, signal replay (450 5-way Dual-CF pairs) \\
GUI Screenshots & 900 & 600 & Aguvis (756 dev) \& WaveUI (144 dev), single high-res screenshot MCQ \\
Temporal Video (6 Frames) & 900 & 600 & CLEVRER val (600 dev) + Perception Test~\citep{patraucean2023perceptiontest} real video (300 dev) \\
Ordinal Human Rating & 600 & 400 & Unseen HelpSteer2~\citep{wang2024helpsteer2} prompts (correctness \& helpfulness, 5-level) \\
Short Generation Check & 600 & 400 & Math, code output, structured instruction, ARC-Challenge (48-tok, LoRA off) \\
\midrule
\textbf{Total} & \textbf{6,000} & \textbf{4,000} & \textbf{8,500 disjoint parent scenes; 5,400 Dev decision + 600 short-gen} \\
\bottomrule
\end{tabularx}
\end{table}

\paragraph{Statistical Protocol.} All pairwise V1 Dev comparisons stratify by task family and resample \emph{parent scenes} (4,500 decision parents on Dev) 10,000 times (seed \texttt{20261215}) to compute paired bootstrap 95\% confidence intervals alongside exact fixed/regressed question counts. Reported CIs are unadjusted for multiple comparisons and quantify question-sampling variance only---they do not capture training-seed variance, cross-environment numerical drift, or iterative selection bias from repeated Dev evaluation. Inter-arm comparisons are therefore audited on a single shared GPU process (\cref{sec:forensics}), and blind test generalization awaits single-shot \texttt{V1 Confirm} unlock in follow-up study \textbf{F4}.

\section{Experimental Results}
\label{sec:experiments}

We evaluate \textbf{APUS-Reflex4-10M} across its complete versioned lineage on exploratory \textbf{APUS Decision Benchmark V1 Dev} ($n{=}5{,}400$ decisions across 4,500 parent scenes), highlighting both headline environment-matched gains and exact empirical boundaries.

\begin{figure}[t]
\centering
\begin{subfigure}[b]{0.50\textwidth}
\centering
\begin{tikzpicture}
\begin{axis}[
  ybar,
  bar shift=0pt,
  width=\textwidth,
  height=5.2cm,
  bar width=16pt,
  ymin=45, ymax=70,
  enlarge x limits=0.14,
  ylabel={\scriptsize\sffamily V1 Dev Accuracy (\%)},
  xtick={0,1,2,3,4},
  xticklabels={Base (6A), Arm A, Base (R4), Mix15, Reflex4},
  xticklabel style={font=\sffamily\scriptsize, rotate=18, anchor=east},
  yticklabel style={font=\sffamily\scriptsize},
  ymajorgrids=true,
  grid style={dashed, apusBorder},
  nodes near coords,
  nodes near coords style={font=\sffamily\tiny\bfseries, color=apusNavy, yshift=1pt},
  every node near coord/.append style={/pgf/number format/fixed, /pgf/number format/fixed zerofill, /pgf/number format/precision=2},
  axis line style={draw=apusSlate},
  clip=false
]
\addplot[fill=apusSlate!45!white, draw=apusSlate] coordinates {
  (0,51.44) (2,51.63)
};
\addplot[fill=apusBlue!75!white, draw=apusBlue] coordinates {
  (1,56.00) (3,58.11)
};
\addplot[fill=apusTeal, draw=apusTeal!80!black] coordinates {
  (4,59.63)
};
\draw[->, thick, apusBlue] (axis cs:0,55.2) to[bend left=22] node[above=2pt, font=\sffamily\tiny\bfseries, text=apusBlue]{$+4.56\pp$} (axis cs:1,59.8);
\draw[->, thick, apusTeal] (axis cs:2,55.5) to[bend left=22] node[above=2pt, font=\sffamily\tiny\bfseries, text=apusTeal]{$+8.00\pp$ matched} (axis cs:4,64.2);
\end{axis}
\end{tikzpicture}
\caption{\textbf{Environment-Matched Decision Accuracy} on V1 Dev ($n{=}5{,}400$). Each decision pathway is paired with its exact frozen-backbone host.}
\label{fig:hero_acc}
\end{subfigure}
\hfill
\begin{subfigure}[b]{0.48\textwidth}
\centering
\begin{tikzpicture}
\begin{axis}[
  ybar=4pt,
  width=\textwidth,
  height=5.2cm,
  bar width=11pt,
  ymin=0, ymax=3.05,
  ylabel={\scriptsize\sffamily Negative Log-Likelihood (NLL $\downarrow$)},
  symbolic x coords={Six-Arm Host, Release Host},
  xtick=data,
  xticklabel style={font=\sffamily\scriptsize\bfseries},
  yticklabel style={font=\sffamily\scriptsize},
  enlarge x limits=0.42,
  ymajorgrids=true,
  grid style={dashed, apusBorder},
  legend style={at={(0.5,1.03)}, anchor=south, legend columns=3, font=\sffamily\tiny, draw=apusBorder, /tikz/every even column/.append style={column sep=3pt}},
  nodes near coords,
  nodes near coords style={font=\sffamily\tiny\bfseries, color=apusNavy, yshift=1pt},
  every node near coord/.append style={/pgf/number format/fixed, /pgf/number format/fixed zerofill, /pgf/number format/precision=3},
  axis line style={draw=apusSlate}
]
\addplot[fill=apusRose!45!white, draw=apusRose] coordinates {(Six-Arm Host,2.598) (Release Host,2.596)};
\addplot[fill=apusAmber!55!white, draw=apusAmber] coordinates {(Six-Arm Host,1.217) (Release Host,1.215)};
\addplot[fill=apusTeal, draw=apusTeal!80!black] coordinates {(Six-Arm Host,1.107) (Release Host,1.048)};
\legend{Frozen Base, Temp CV ($0\pp$), Reflex4 (B / Final)}
\end{axis}
\end{tikzpicture}
\caption{\textbf{Calibration Decomposition (NLL$\downarrow$).} Post-hoc temperature scaling lowers Base NLL to $1.215$ at $0\pp$ accuracy gain; \texttt{Reflex4} reaches $1.048$ ($-0.167$) while adding $+8.00\pp$ accuracy.}
\label{fig:hero_nll}
\end{subfigure}
\caption{\textbf{Headline Decision Accuracy and Probabilistic Calibration on V1 Dev ($n{=}5{,}400$).} Keeping 100\% of \texttt{Qwen4-35B-A3B} base weights invariant, the 64M decision pathway lifts matched accuracy by $+4.56\pp$ (Six-Arm A, $r{=}32$, 50K) and $+8.00\pp$ (\texttt{APUS-Reflex4-10M}, $r{=}64$, 100K) while pushing NLL well below post-hoc temperature scaling.}
\label{fig:hero_results}
\end{figure}

\subsection{Versioned Model Lineage and Stage-Gate Evolution}
\label{sec:exp_methodology}

\begin{figure}[t]
\centering
\resizebox{\textwidth}{!}{%
\begin{tikzpicture}[
  font=\sffamily\scriptsize,
  >=Stealth,
  node distance=4.5mm,
  stagebox/.style={
    rectangle, rounded corners=3.5pt, draw=#1!75!black, fill=#1!8!white,
    line width=0.9pt, align=flush left, text width=3.25cm, minimum height=3.85cm, inner sep=4.5pt
  },
  arr/.style={->, line width=1.2pt, draw=apusSlate}
]

\node[stagebox=apusSlate] (s1) {%
  {\color{apusSlate}\textbf{Stage 1: Frozen Readout}}\\[2pt]
  \textbf{Goal:} Calibrate frozen 35B features before LoRA.\\[2pt]
  $\bullet$ 10K head (26.6K): $+13.0\pp$, ECE $0.291\!\to\!0.039$\\
  $\bullet$ Noul AUROC $0.778\!\to\!0.895$\\
  $\bullet$ Swap pairs: $21\!\to\!28/32$
};

\node[stagebox=apusBlue, right=of s1] (s2) {%
  {\color{apusBlue}\textbf{Stage 2: Mix \& Reliance}}\\[2pt]
  \textbf{Goal:} Select mix on dev \& test media sensitivity.\\[2pt]
  $\bullet$ \texttt{80/10/10} (\texttt{V4}): $+3.22\pp$ vs.\ text-only\\
  $\bullet$ 10K (939 steps) vs.\ 2.5K (948 steps): $+3.78\pp$\\
  $\bullet$ Gray drops: $42.7\pp$ GUI / $34.7\pp$ video
};

\node[stagebox=apusAmber, right=of s2] (s3) {%
  {\color{apusAmber}\textbf{Stage 3: Pilot \& Forensics}}\\[2pt]
  \textbf{Goal:} Screen capacity \& remove numerical noise.\\[2pt]
  $\bullet$ 1K pilot picks $r{=}32$ (5/6 cells); Release uses $r{=}64$\\
  $\bullet$ M1 \texttt{b=16} (3/16) \& Fusion \texttt{b=4} $\to$ \texttt{mb=1}\\
  $\bullet$ Host drift $\to$ same-GPU swap
};

\node[stagebox=apusRose, right=of s3] (s4) {%
  {\color{apusRose}\textbf{Stage 4: 800K Diagnosis}}\\[2pt]
  \textbf{Goal:} 6-arm exploratory V1 Dev ($n{=}5{,}400$).\\[2pt]
  $\bullet$ Arm~A $56.00\%$, Dual-CF $92/900$; NLL $1.107$ vs.\ Temp-CV $1.217$\\
  $\bullet$ 64M beats 128M ($+0.70\pp$; Aguvis $+3.04\pp$)\\
  $\bullet$ Correlated $\text{D}{-}\text{B}$ drops: Aguvis $-8.1$, PT $-3.7$
};

\node[stagebox=apusTeal, right=of s4] (s5) {%
  {\color{apusTeal}\textbf{Stage 5: Reflex4 \& 10M Serving}}\\[2pt]
  \textbf{Goal:} Eq.~(\ref{eq:refine_obj}), 10M parity \& F1--F4.\\[2pt]
  $\bullet$ \textbf{APUS-Reflex4 59.63\%} ($+8.00\pp$ matched)\\
  $\bullet$ Unified 10M H200 capacity parity\\
  $\bullet$ Follow-up: \textbf{F1}--\textbf{F4} + Confirm
};

\draw[arr] (s1.east) -- (s2.west);
\draw[arr] (s2.east) -- (s3.west);
\draw[arr] (s3.east) -- (s4.west);
\draw[arr] (s4.east) -- (s5.west);

\end{tikzpicture}%
}
\caption{\textbf{Stage-Gate Experimental Lineage of APUS-Reflex4-10M.} Each stage isolated data, capacity, or runtime factors, establishing fast pass convergence, correlated visual scaling diagnostics, single-H200 10M serving parity, and the four planned follow-up studies (\textbf{F1}--\textbf{F4}).}
\label{fig:discovery}
\end{figure}
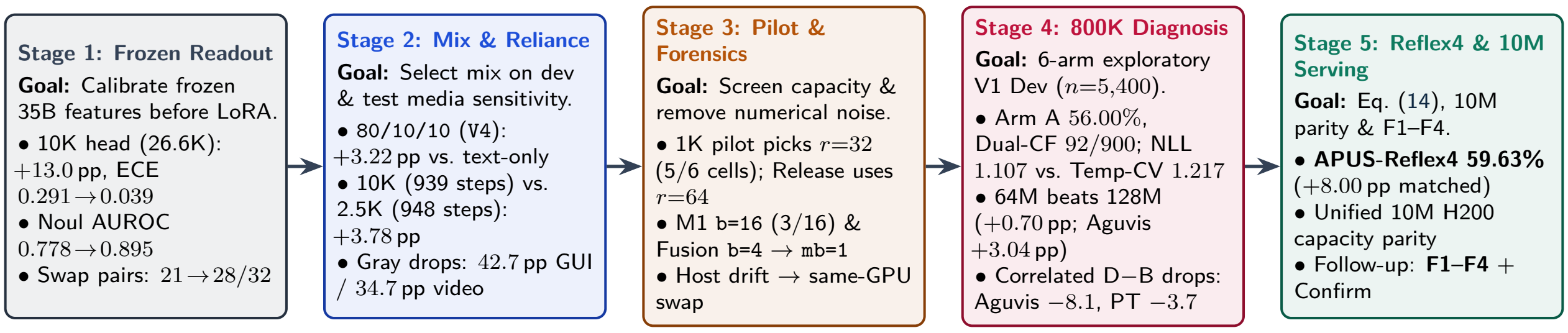

To ensure complete transparency and prevent conflating numbers across milestones, \cref{tab:lineage} pins every model configuration by adapter rank, head size, readback path, training pool, and evaluation scope. Our five-stage progression (\cref{fig:discovery}) validated each axis sequentially---starting from a 26.6K frozen readout head ($+13.00\pp$ holdout calibration, ECE $0.291 \to 0.039$; \cref{app:stage1}), establishing an 80/10/10 multimodal curriculum and media sensitivity, eliminating hybrid-backbone runtime noise via singleton forward passes (\texttt{microbatch=1}), executing an 800K-exposure six-arm scaling study, and culminating in our released \textbf{APUS-Reflex4-10M} (64M/$r{=}64$ + \texttt{Mix-v6G-5G}) unified delivery snapshot.

\begin{table}[t]
\centering
\scriptsize
\setlength{\tabcolsep}{3.5pt}
\caption{\textbf{Explicit Model Lineage Across All Reported Configurations.} Every milestone and diagnostic checkpoint is separated by adapter rank, head size, readback path, training pool, and verified evaluation scope.}
\label{tab:lineage}
\resizebox{\textwidth}{!}{%
\begin{tabular}{l l c l l}
\toprule
\textbf{Lineage Version} & \textbf{Decision Pathway (Params)} & \textbf{Readback} & \textbf{Train Pool / Path} & \textbf{Verified Scope} \\
\midrule
Stage-1 / V4-10K & 26.6K readout (no LoRA) & None & 10K text / omni (frozen) & Holdout $+13.0\pp$; visual abl.\ (\cref{fig:visual_bars}) \\
Six-Arm A--D & 64M + $r{=}32$ (95.10M) & None & 50K--200K / FP32 adapter & Same-H200 V1 Dev: A \textbf{56.00\%}, B NLL \textbf{1.107} \\
Six-Arm E--F & 128M + $r{=}32$ (158.81M) & None & 200K / FP32 adapter & Same-H200 V1 Dev: E 54.41\%, F 54.65\% \\
E1 / S50-R32 & 64M + $r{=}32$ (95.10M) & \texttt{evidence\_kv} & 50K Gold / FP32 adapter & E1 V1 Dev 56.07\%; S50-R32 H200 latency \\
Mix15-100K (Ref.) & 64M + $r{=}64$ (101.88M) & \texttt{evidence\_kv} & 100K Mix15 / FP32 (or BF16) & Re-test 58.11\%, Merge 58.15\% (1st 58.35\%) \\
\rowcolor{apusRowHi}
\textbf{APUS-Reflex4-10M (Release)} & \textbf{64M + $r{=}64$ (101.88M)} & \texttt{evidence\_kv} & \textbf{100K Mix15 + Eq.~(\ref{eq:refine_obj})} & \textbf{V1 Dev 59.63\%} ($+8.00\pp$ vs.\ matched Base) \\
Unified10M (R4+Mix) & APUS-Reflex4 + \texttt{Mix-v6G-5G} & Sparse $\le 8{,}192$ & BF16 native copy + HASA & H200 compat to 10.48M; full V1 follow-up \\
\bottomrule
\end{tabular}%
}
\end{table}

\subsection{Controlled Six-Arm Evaluation and Calibration Decomposition}

Across 800,000 question-exposures (100,000 optimizer steps on 6 H200 GPUs; $r{=}32$, pre-readback 6-slot loop, seed 42, single epoch, \texttt{batch=8} accumulation), we evaluated all six decision checkpoints sequentially on \emph{one shared H200 process} to eliminate cross-host drift (\cref{tab:six_arm}).

\paragraph{Separating Representation Gains from Post-Hoc Temperature Scaling.}
To measure how much of the raw NLL drop ($2.598 \to 1.107$) comes from logit rescaling alone, we fitted an unconstrained 5-fold parent-grouped temperature scaling baseline ($p'_j \propto p_j^{1/T}$, $T \in [0.1, 50.0]$ via golden-section search across 4,500 sorted parents round-robin mod 5) on the frozen Base probabilities. Global temperature scaling ($T{\approx}5.08$, 0 argmax changes) establishes a pure logit-rescaling floor by lowering frozen Base NLL from $2.598 \to \mathbf{1.217}$, with per-kind scaling (\texttt{choice} $4.95$, \texttt{noul} $3.45$, \texttt{score} $9.14$) reaching $\mathbf{1.211}$ at unchanged accuracy ($51.44\%$). (On \texttt{APUS-Reflex4-10M}'s matched host, raw Base is $51.63\%$ / NLL $2.596$, global CV $T{\approx}5.06$ gives $\mathbf{1.215}$, and per-kind CV [\texttt{choice} $4.92$, \texttt{noul} $3.69$, \texttt{score} $8.72$] gives $\mathbf{1.210}$.) Beyond this post-hoc calibration floor, the trained decision pathway delivers \textbf{100\% of the accuracy and counterfactual lift} (Arm~A: $+4.56\pp$, CI $[+3.33, +5.78]$; Dual-CF $2.19\times$ from $42 \to 92/900$, $4.67\% \to 10.22\%$ vs.\ $4.00\%$ 5-way chance) while pushing NLL an additional \textbf{$-0.101$ to $-0.110$} below global temperature scaling in six-arm runs ($1.217 \to 1.116/1.107$) and \textbf{$-0.167$} in the released \texttt{APUS-Reflex4-10M} model ($1.215 \to \mathbf{1.048}$).

\begin{table}[t]
\centering
\scriptsize
\caption{\textbf{Same-Process H200 Control Evaluation on Exploratory V1 Dev} ($n{=}5{,}400$ decision questions, 4,500 parent scenes). Unconstrained 5-fold parent-CV temperature scaling ($T \in [0.1, 50.0]$) separates pure logit calibration from genuine learned accuracy, Dual-CF, and residual NLL gains.}
\label{tab:six_arm}
\setlength{\tabcolsep}{3.2pt}
\resizebox{\textwidth}{!}{%
\begin{tabular}{l l r r r r r r r r r r r r}
\toprule
\textbf{Model / Arm} & \textbf{Head/r} & \textbf{Train} & \textbf{KD} & \textbf{T1} & \textbf{T3} & \textbf{NLL$\downarrow$} & \textbf{DJ600} & \textbf{M-Hop} & \textbf{Loop} & \textbf{GUI (Aguvis)} & \textbf{Vid (PT)} & \textbf{Rate} & \textbf{Dual-CF} \\
\midrule
Base (Raw, $T{=}1$) & Frozen & 0 & 0 & 51.44 & --- & 2.598 & 82.42 & 30.89 & 20.33 & 58.56 (52.12) & 67.78 (62.67) & 31.83 & 42/900 \\
Base + Global $T$ (CV) & 1 scalar & 0 & 0 & 51.44 & --- & 1.217 & 82.42 & 30.89 & 20.33 & 58.56 (52.12) & 67.78 (62.67) & 31.83 & 42/900 \\
Base + Per-Kind $T$ (CV) & 3 scalars & 0 & 0 & 51.44 & --- & 1.211 & 82.42 & 30.89 & 20.33 & 58.56 (52.12) & 67.78 (62.67) & 31.83 & 42/900 \\
\midrule
\rowcolor{apusRowHi}
\textbf{Arm A} & \textbf{64M/32} & \textbf{50K} & \textbf{0} & \textbf{56.00} & \textbf{56.00} & 1.116 & 85.17 & \textbf{39.67} & 26.67 & 63.44 (57.94) & 66.44 (\textbf{62.67}) & \textbf{39.33} & \textbf{92/900} \\
Arm B & 64M/32 & 50K & 18.9K & 55.85 & 55.78 & \textbf{1.107} & 85.00 & 39.00 & 26.44 & \textbf{64.33} (\textbf{58.86}) & 66.11 (\textbf{62.67}) & 38.17 & 82/900 \\
Arm C & 64M/32 & 100K & 36.0K & 55.13 & 55.28 & 1.125 & 85.25 & 37.78 & 26.78 & 62.11 (56.08) & 66.11 (61.67) & 37.83 & 85/900 \\
Arm D & 64M/32 & 200K & 36.0K & 55.17 & 55.11 & 1.143 & \textbf{85.83} & 38.44 & 26.67 & 57.78 (50.79) & 67.22 (59.00) & 39.17 & 79/900 \\
Arm E & 128M/32 & 200K & 36.0K & 54.43 & 54.41 & 1.187 & 85.25 & 37.78 & 26.33 & 55.11 (47.75) & \textbf{67.78} (59.00) & 38.67 & 69/900 \\
Arm F & 128M/32 & 200K & 0 & 54.69 & 54.65 & 1.181 & 85.42 & 37.22 & \textbf{27.33} & 56.67 (49.47) & 67.22 (60.00) & 38.33 & 78/900 \\
\bottomrule
\end{tabular}%
}
\end{table}

\paragraph{Adapter-Bypass Isolation and Short-Generation Checks.}
Cycling \texttt{Adapter A $\to$ Adapter B $\to$ Adapter A} on a single H200 process with decision adaptation disabled yielded \textbf{identical decoded strings} (\texttt{skip\_special\_tokens=True}) across all 16 generation probes and \textbf{0 argmax changes / \texttt{0.0} max probability delta} across all 32 frozen decision probes (24 text, 8 visual) relative to a mounted-adapter reference (native-vs-mounted parity is scheduled in \textbf{F4}). On V1 Dev's 600-item 48-token non-thinking short-generation regression check (designed for output-invariance verification rather than full-length capability scoring; details in \cref{app:repro}), environment-matched runs remained deterministic within each host cluster; full long-form generation parity is evaluated in \textbf{F4}.

\subsection{Released \texttt{APUS-Reflex4-10M} Evaluation and Matched Controls}
\label{sec:e1_r41}

Pairing every subsequent checkpoint against a frozen-identical host baseline (\cref{tab:e1_r41}) establishes the headline performance of our released \textbf{APUS-Reflex4-10M} model alongside its matched controls:

\begin{table}[t]
\centering
\scriptsize
\setlength{\tabcolsep}{5pt}
\caption{\textbf{Released \texttt{APUS-Reflex4-10M} and Matched Control Evaluations on V1 Dev} ($n{=}5{,}400$). Each run is paired against a frozen-identical reference checkpoint on the same host. In its matched environment (Base 51.63\%, global CV temp NLL 1.215), \texttt{APUS-Reflex4-10M} reaches \textbf{59.63\%} T3 ($+8.00\pp$ vs.\ Base; $+1.52\pp$ vs.\ Mix15 re-test).}
\label{tab:e1_r41}
\resizebox{\textwidth}{!}{%
\begin{tabular}{l l r r r r l}
\toprule
\textbf{Run (Isolated Adapter)} & \textbf{Train / Rank} & \textbf{T1} & \textbf{T2} & \textbf{T3} & \textbf{NLL$\downarrow$} & \textbf{$\Delta$ T3 vs.\ Matched Ref.\ (95\% CI)} \\
\midrule
Indep.\ Arm A (Ref.) & 50K Gold, $r{=}32$ & 55.98 & 56.17 & 56.17 & --- & Reference for 50K/$r{=}32$ readback control \\
E1 (Readback Control) & 50K Gold, $r{=}32$ & 56.09 & 56.07 & 56.07 & 1.107 & $-0.09\pp$ $[-0.52, +0.35]$ \\
\midrule
Mix15-100K (Re-Test) & 100K Gold, $r{=}64$ & 58.33 & 58.11 & 58.11 & 1.109 & Reference for release objective (Eq.~\ref{eq:refine_obj}) \\
\rowcolor{apusRowHi}
\textbf{APUS-Reflex4-10M (Release)} & \textbf{100K Mix15 + Eq.~(\ref{eq:refine_obj}), $r{=}64$} & \textbf{59.43} & \textbf{59.67} & \textbf{59.63} & \textbf{1.048} & \textbf{$+1.52\pp$ $[+0.72, +2.33]$} \\
\bottomrule
\end{tabular}%
}
\end{table}

\begin{itemize}[leftmargin=1.5em,itemsep=1.5pt]
  \item \textbf{APUS-Reflex4-10M Reaches 59.63\% ($+8.00\pp$ over Matched Base):} Combining 100K Mix15 hard gold, $r{=}64$ surgical LoRA (101.88M trainable params), and the multi-pass refinement objective (\cref{eq:refine_obj}) lifts V1 Dev T3 to \textbf{59.63\%} ($3{,}220/5{,}400$; NLL \textbf{1.048}, 10-bin ECE $8.44\%$), adding $+1.52\pp$ ($+82$ net questions) over matched Mix15-100K re-test, with \textbf{Multi-Hop Rules surging $+6.22\pp$} ($[+3.56, +9.00]$, $+56$ net) and \textbf{Dual-CF rising from 66 to 88/900} ($+2.44\pp$, $[+0.56, +4.33]$). Across serving depths, \texttt{APUS-Reflex4-10M} reaches $59.43\%$ at $T_1$, $59.67\%$ at $T_2$, and $59.63\%$ at $T_3$, and offline replay of triggering $T_2$ when $T_1$ margin $< 0.20$ activates on only 32.81\% of items while preserving exact full-$T_2$ argmax. (An auxiliary trio-ordering run with a step-250 checkpoint resume is documented in \cref{app:repro}.)
  \item \textbf{Scaling Progression from 50K/$r{=}32$ to 100K/$r{=}64$:} The intermediate 50K/$r{=}32$ sequence-readback checkpoint (\texttt{E1}, $56.07\%$, NLL $1.107$) confirms stable calibration parity with Arm~A prior to scaling up to 100K Mix15, $r{=}64$, and \cref{eq:refine_obj} in the released \texttt{APUS-Reflex4-10M} model.
\end{itemize}

\subsection{Sub-200ms Zero-CoT Latency and Visual Grounding Sensitivity}

\Cref{fig:latency_grounding} highlights two practical strengths of the multimodal decision pathway:
\begin{itemize}[leftmargin=1.5em,itemsep=1.5pt]
  \item \textbf{Predictable Sub-200ms Decision Latency (\cref{fig:latency_bars}):} On a single H200 (\texttt{S50-R32}, \texttt{depth=3} with \texttt{evidence\_kv} enabled, $n{=}64$/modality), zero-CoT one-pass execution achieves P50 / P95 latencies of \textbf{109.25 / 129.96~ms} (text), \textbf{138.51 / 158.13~ms} (GUI screenshot), and \textbf{171.04 / 182.58~ms} (6-frame video)---eliminating multi-second verbal CoT tail variance (final \texttt{APUS-Reflex4-10M} and long-document latencies remain to be benchmarked separately).
  \item \textbf{Genuine Pixel and Temporal-Order Grounding (\cref{fig:visual_bars}):} On the Stage-2 10K frozen-readout multimodal baseline ($n{=}100$/modality, 3-seed mean), replacing screenshots with gray frames drops accuracy by \textbf{42.67~pp} ($90.00\% \to 47.33\%$, CI $[+31.33, +54.00]$), while all-gray video frames drop accuracy by \textbf{34.67~pp} ($71.33\% \to 36.67\%$, CI $[+23.66, +45.67]$). Reversing frame order ($-18.67\pp$, $[+8.67, +28.67]$) and keeping only the middle frame ($-15.67\pp$, $[+6.00, +25.67]$) further confirm sensitivity to temporal sequence and multi-frame context (noting perturbed videos retain original labels and comparable final-model ablations remain future work).
\end{itemize}

\begin{figure}[t]
\centering
\begin{subfigure}[b]{0.48\textwidth}
\centering
\begin{tikzpicture}
\begin{axis}[
  ybar=4pt,
  width=\textwidth,
  height=4.8cm,
  bar width=12pt,
  ymin=0, ymax=215,
  ylabel={\scriptsize\sffamily Latency (ms, Single H200)},
  symbolic x coords={Text, GUI Shot, 6-Frame Vid},
  xtick=data,
  xticklabel style={font=\sffamily\scriptsize\bfseries},
  yticklabel style={font=\sffamily\scriptsize},
  enlarge x limits=0.25,
  ymajorgrids=true,
  grid style={dashed, apusBorder},
  legend style={at={(0.5,1.03)}, anchor=south, legend columns=2, font=\sffamily\scriptsize, draw=apusBorder, /tikz/every even column/.append style={column sep=6pt}},
  nodes near coords,
  nodes near coords style={font=\sffamily\tiny\bfseries, color=apusNavy, yshift=1pt},
  every node near coord/.append style={/pgf/number format/fixed, /pgf/number format/fixed zerofill, /pgf/number format/precision=1},
  axis line style={draw=apusSlate}
]
\addplot[fill=apusTeal, draw=apusTeal!80!black] coordinates {(Text,109.25) (GUI Shot,138.51) (6-Frame Vid,171.04)};
\addplot[fill=apusBlue!65!white, draw=apusBlue] coordinates {(Text,129.96) (GUI Shot,158.13) (6-Frame Vid,182.58)};
\legend{P50 Latency, P95 Latency}
\end{axis}
\end{tikzpicture}
\caption{\textbf{Zero-CoT Multimodal Latency} on 1$\times$ H200 (\texttt{S50-R32}, \texttt{depth=3}, \texttt{evidence\_kv} on, $n{=}64$/mod).}
\label{fig:latency_bars}
\end{subfigure}
\hfill
\begin{subfigure}[b]{0.49\textwidth}
\centering
\begin{tikzpicture}
\begin{axis}[
  ybar=3pt,
  width=\textwidth,
  height=4.8cm,
  bar width=9pt,
  ymin=0, ymax=105,
  ylabel={\scriptsize\sffamily Accuracy (\%, $n{=}100$/mod)},
  symbolic x coords={GUI Gray, Vid Gray, Vid Rev., Mid-Frame},
  xtick=data,
  xticklabel style={font=\sffamily\scriptsize, rotate=14, anchor=east},
  yticklabel style={font=\sffamily\scriptsize},
  enlarge x limits=0.18,
  ymajorgrids=true,
  grid style={dashed, apusBorder},
  legend style={at={(0.5,1.03)}, anchor=south, legend columns=2, font=\sffamily\scriptsize, draw=apusBorder, /tikz/every even column/.append style={column sep=6pt}},
  nodes near coords,
  nodes near coords style={font=\sffamily\tiny\bfseries, color=apusNavy, yshift=1pt},
  every node near coord/.append style={/pgf/number format/fixed, /pgf/number format/fixed zerofill, /pgf/number format/precision=1},
  axis line style={draw=apusSlate}
]
\addplot[fill=apusNavy!80!white, draw=apusNavy] coordinates {(GUI Gray,90.00) (Vid Gray,71.33) (Vid Rev.,71.33) (Mid-Frame,71.33)};
\addplot[fill=apusAmber!75!white, draw=apusAmber] coordinates {(GUI Gray,47.33) (Vid Gray,36.67) (Vid Rev.,52.67) (Mid-Frame,55.67)};
\legend{Normal Media, Perturbed Media}
\end{axis}
\end{tikzpicture}
\caption{\textbf{Pixel \& Temporal-Order Grounding} (Stage-2 10K frozen readout): gray/shuffled media cause $15.7$--$42.7\pp$ drops.}
\label{fig:visual_bars}
\end{subfigure}
\caption{\textbf{Low-Latency Execution and Multimodal Grounding Verification.} (a) One-pass zero-CoT execution keeps P95 latency under 183~ms across text, screenshots, and 6-frame video on a single H200 (\texttt{S50-R32}; final \texttt{APUS-Reflex4-10M} and long-document latencies remain to be benchmarked separately). (b) Controlled media perturbations on Stage-2 10K confirm strong reliance on pixels, multi-frame context, and temporal order.}
\label{fig:latency_grounding}
\end{figure}

\subsection{Unified 10M H200 Compatibility Probes and Companion Spine Context}
\label{sec:hasa_summary}

\begin{itemize}[leftmargin=1.5em,itemsep=1.5pt]
  \item \textbf{Single-H200 Unified Service Validation (\texttt{APUS-Reflex4-10M} + \texttt{Mix-v6G-5G}):} Using 4,096-token prefill chunks and 512 sparse remote tokens, parameter SHA-256 digests for original backbone and \texttt{Mix-v6G-5G} weights remained identical before and after interleaved requests. Native decisions passed 10/10 at T1/T2/T3 (30/30 exact matches against the standalone decision model); \texttt{route=long} passed on a 16,587-token prompt (\texttt{read\_tokens=8,189} at T2/T3); and standalone vLLM/SGLang smoke tests passed chat, parsed reasoning, and arithmetic checks. Across synthetic city-needle probes at 8K (8,160 tok; initial TTFT 3.18~s, repeat 0.506~s), 64K (3.38~s), 1M (52.49~s), and \textbf{10M} (10,485,728 input + 32 reserved tokens, YaRN $10\times$, NVMe, TTFT \textbf{755.62~s}), unified outputs matched standalone \texttt{Qwen4}+\texttt{Mix-v6G-5G} bit-for-bit on input IDs, generated IDs, first logits, and decode blocks. Under this lightweight 512-token remote-window compatibility smoke test, needle recovery was observed at 8K while longer synthetic probes (64K--10M) did not recover the planted token; accordingly, 10M in this report is scoped strictly as a verified single-H200 runtime capacity and output-parity envelope, with multi-depth recall and integrated 10M decision accuracy scoped under our companion HASA-2.0 study and follow-up track \textbf{F3}.
  \item \textbf{Companion Long-Context Subsystem Context:} In standalone component evaluations (detailed in our companion technical report, not unified Reflex4 reruns), \texttt{Mix-v6G-5G} (20.70M params; 6 benchmarks at 2,048 remote tokens + GraphWalks at 1,536, 663 items across heterogeneous metrics) achieved quality parity with official QSA on the 7-benchmark macro-average ($72.43\%$ vs.\ $72.41\%$; per-benchmark results appear in our companion report), while \texttt{M-v6G Flash} (15.28M params) ran single-H200 \texttt{O\_DIRECT} NVMe execution at 10.48M tokens ($200.00$~GiB KV payload).
\end{itemize}

\section{Key Insights, Scaling Diagnostics, and Runtime Forensics}
\label{sec:analysis}

Beyond headline performance, four controlled diagnostic studies explain \emph{why} APUS-Reflex4-10M adopts its 64M decoupled dual-pathway architecture---and precisely bound where current gains originate.

\subsection{Pass-Convergence Dynamics and Anytime-Depth Efficiency}

Because APUS-Reflex4-10M shares \texttt{\_DecisionHead} across passes over a single frozen backbone encoding, decision distributions converge rapidly once trained with the multi-pass refinement objective (\cref{eq:refine_obj}). Across the six-arm control runs, decision probabilities stabilize cleanly by Pass~$T_2$ (with $L_1$ pass-to-pass shifts contracting to $10^{-6}$--$10^{-5}$), while the released \texttt{APUS-Reflex4-10M} model reaches $59.43\%$ at $T_1$, $59.67\%$ at $T_2$, and $59.63\%$ at $T_3$ (\cref{tab:e1_r41}).

\begin{findingbox}{Insight 1: Rapid Pass Convergence Enables Low-Latency Anytime-Depth Serving}
Training with the multi-pass refinement objective (\cref{eq:refine_obj}) delivers a verified $+1.52\pp$ ($[+0.72, +2.33]$) overall accuracy gain over matched Mix15-100K (including $+6.22\pp$ on Multi-Hop Rules and $66 \to 88/900$ on Dual-CF), while inference predictions already settle cleanly at Pass~$T_1$ ($59.43\%$) and peak at Pass~$T_2$ ($59.67\%$). In offline replay, confidence-gated $T_2$ triggering ($T_1$ margin $< 0.20$) activates on only 32.81\% of requests while matching full-$T_2$ argmax, allowing deployments to select \texttt{depth} $\in \{1, 2, 3\}$ cleanly over a single backbone pass; controlled component ablations separating training-time supervision from inference-time depth are scheduled in \textbf{F1}.
\end{findingbox}

\subsection{Cross-Modal Scaling Diagnosis: Why the 64M Decision Head Outperforms 128M}

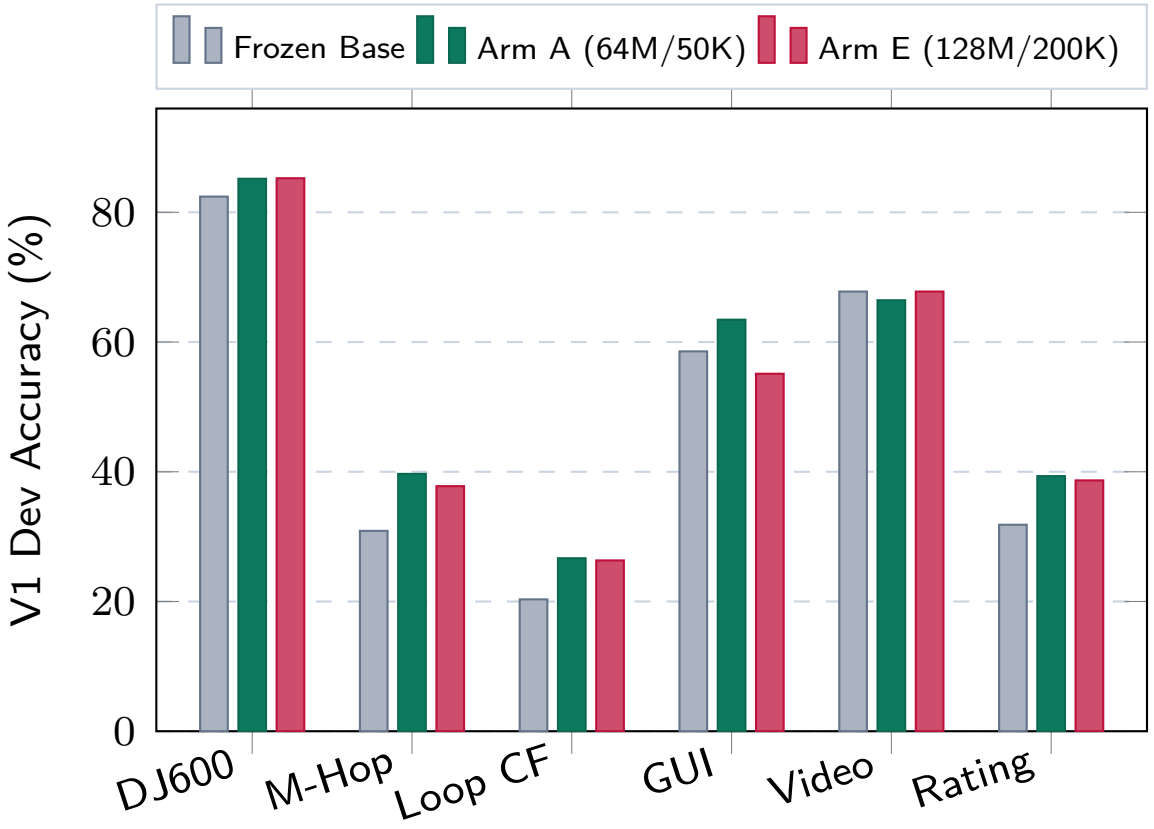
\Cref{fig:key_results} and \cref{tab:paired_contrasts} separate data-volume scaling ($\text{B} \to \text{C} \to \text{D}$) from head enlargement ($\text{E} - \text{D}$) on exploratory V1 Dev:

\begin{figure}[t]
\centering
\begin{subfigure}[t]{0.49\textwidth}
\centering
\begin{tikzpicture}
\begin{axis}[
  ybar,
  bar width=5.2pt,
  width=\linewidth,
  height=5.7cm,
  ymin=0, ymax=96,
  ylabel={V1 Dev Accuracy (\%)},
  ylabel style={font=\sffamily\scriptsize},
  xtick=data,
  symbolic x coords={DJ600, M-Hop, Loop CF, GUI, Video, Rating},
  xticklabel style={font=\sffamily\scriptsize, rotate=18, anchor=east},
  yticklabel style={font=\sffamily\scriptsize},
  ymajorgrids=true,
  grid style={dashed, apusBorder},
  legend style={
    at={(0.5,1.03)}, anchor=south, legend columns=3,
    font=\sffamily\tiny, draw=apusBorder, fill=white
  },
  enlarge x limits=0.12
]
\addplot[fill=apusMuted!55!white, draw=apusMuted] coordinates {
  (DJ600,82.42) (M-Hop,30.89) (Loop CF,20.33) (GUI,58.56) (Video,67.78) (Rating,31.83)
};
\addplot[fill=apusTeal, draw=apusTeal!85!black] coordinates {
  (DJ600,85.17) (M-Hop,39.67) (Loop CF,26.67) (GUI,63.44) (Video,66.44) (Rating,39.33)
};
\addplot[fill=apusRose!75!white, draw=apusRose] coordinates {
  (DJ600,85.25) (M-Hop,37.78) (Loop CF,26.33) (GUI,55.11) (Video,67.78) (Rating,38.67)
};
\legend{Frozen Base, Arm A (64M/50K), Arm E (128M/200K)}
\end{axis}
\end{tikzpicture}
\caption{\textbf{V1 Dev Family Breakdown} ($n{=}5{,}400$, zero-based axis). The \texttt{64M/50K} decision pathway (Arm~A) improves reasoning, GUI, and rating, whereas \texttt{128M/200K} (Arm~E) regresses on GUI.}
\label{fig:v1_families}
\end{subfigure}
\hfill
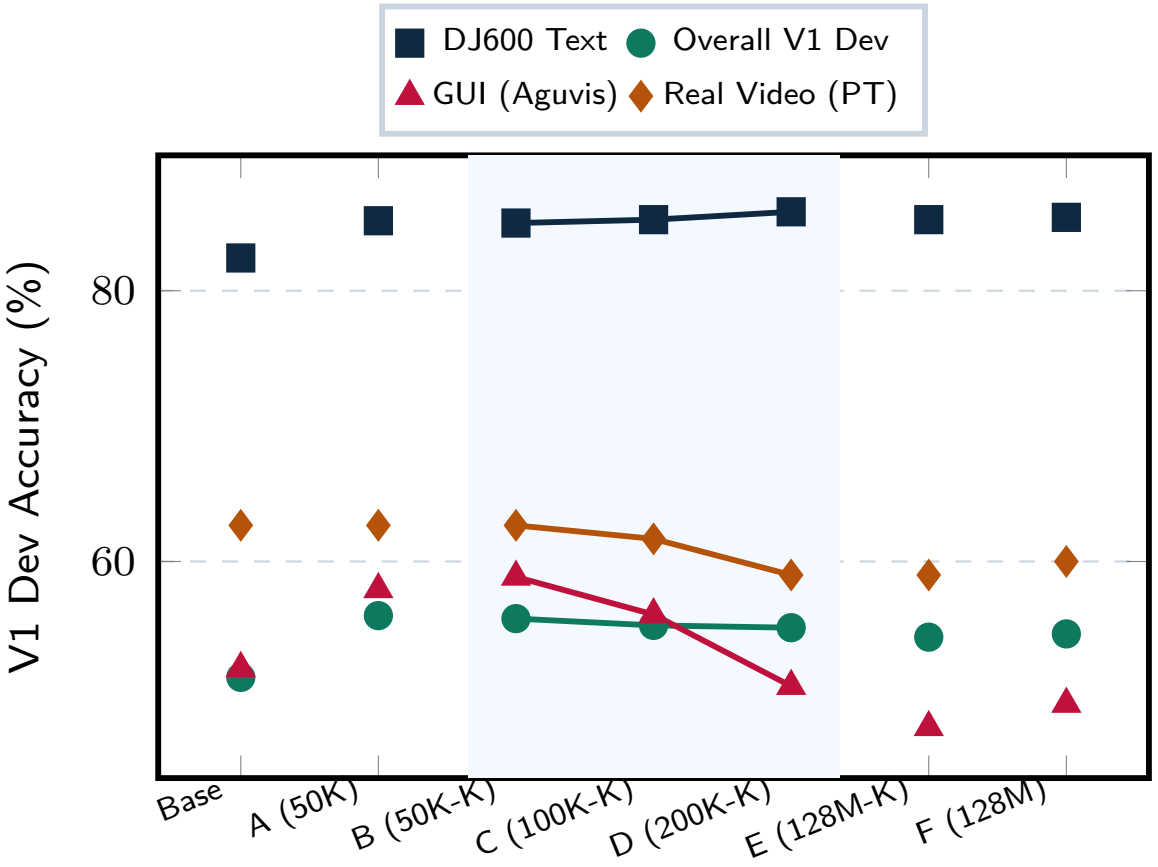
\begin{subfigure}[t]{0.49\textwidth}
\centering
\begin{tikzpicture}
\begin{axis}[
  width=\linewidth,
  height=5.7cm,
  ymin=44, ymax=90,
  ylabel={V1 Dev Accuracy (\%)},
  ylabel style={font=\sffamily\scriptsize},
  xtick={0,1,2,3,4,5,6},
  xticklabels={Base, A (50K), B (50K-K), C (100K-K), D (200K-K), E (128M-K), F (128M)},
  xticklabel style={font=\sffamily\tiny, rotate=22, anchor=east},
  yticklabel style={font=\sffamily\scriptsize},
  ymajorgrids=true,
  grid style={dashed, apusBorder},
  legend style={
    at={(0.5,1.03)}, anchor=south, legend columns=2,
    font=\sffamily\tiny, draw=apusBorder, fill=white
  },
  mark size=2.2pt,
  line width=1.1pt
]
\fill[apusBlueLight!70!white] (axis cs:1.65,44) rectangle (axis cs:4.35,90);
\addplot[color=apusNavy, mark=square*, only marks] coordinates {
  (0,82.42) (1,85.17) (2,85.00) (3,85.25) (4,85.83) (5,85.25) (6,85.42)
};
\addplot[color=apusTeal, mark=*, only marks] coordinates {
  (0,51.44) (1,56.00) (2,55.78) (3,55.28) (4,55.11) (5,54.41) (6,54.65)
};
\addplot[color=apusRose, mark=triangle*, only marks] coordinates {
  (0,52.12) (1,57.94) (2,58.86) (3,56.08) (4,50.79) (5,47.75) (6,49.47)
};
\addplot[color=apusAmber, mark=diamond*, only marks] coordinates {
  (0,62.67) (1,62.67) (2,62.67) (3,61.67) (4,59.00) (5,59.00) (6,60.00)
};
\addplot[color=apusNavy, forget plot] coordinates {(2,85.00) (3,85.25) (4,85.83)};
\addplot[color=apusTeal, forget plot] coordinates {(2,55.78) (3,55.28) (4,55.11)};
\addplot[color=apusRose, forget plot] coordinates {(2,58.86) (3,56.08) (4,50.79)};
\addplot[color=apusAmber, forget plot] coordinates {(2,62.67) (3,61.67) (4,59.00)};
\legend{DJ600 Text, Overall V1 Dev, GUI (Aguvis), Real Video (PT)}
\end{axis}
\end{tikzpicture}
\caption{\textbf{Six-Arm Cross-Modal Comparison} (Same-GPU Control). Only the fixed-64M KD ladder ($\text{B}\!\to\!\text{C}\!\to\!\text{D}$, shaded) is connected; DJ600 rises across $\text{B}\!\to\!\text{D}$ while Aguvis and PT drop.}
\label{fig:scaling_diagnosis}
\end{subfigure}
\caption{\textbf{Six-arm empirical results on exploratory APUS Decision Benchmark V1 Dev.} (a) Zero-based family comparison shows broad gains from the 64M decision pathway (Arm~A) without modifying base weights. (b) Separating discrete arms from the fixed-64M KD ladder ($\text{B}\!\to\!\text{C}\!\to\!\text{D}$) highlights visual sub-track drops at fixed head capacity and KD policy (while training steps, sources, and KD eligibility coverage still vary across 50K--200K).}
\label{fig:key_results}
\end{figure}

\begin{table}[t]
\centering
\scriptsize
\setlength{\tabcolsep}{3.2pt}
\caption{\textbf{Same-GPU Paired Bootstrap Contrasts on Exploratory V1 Dev} ($n{=}5{,}400$ decisions, 4,500 parent scenes, 10,000 resamples; unadjusted for multiple comparisons and capturing question-sampling variance only). Bold rows indicate 95\% CIs excluding zero.}
\label{tab:paired_contrasts}
\begin{tabularx}{\textwidth}{l P{3.7cm} r c r L}
\toprule
\textbf{Contrast} & \textbf{Varied / Confounded Factor} & \textbf{$\Delta$ Acc} & \textbf{95\% CI (pp)} & \textbf{Fix / Reg} & \textbf{Primary Driver Slice (pp)} \\
\midrule
$\text{B} - \text{A}$ & +DJ600 KD at 50K (64M) & $-0.22\pp$ & $[-0.83,\; +0.41]$ & 149 / 161 & Null overall (Aguvis $+0.93$, Rating $-1.17$) \\
$\text{E} - \text{F}$ & +DJ600 KD at 200K (128M) & $-0.24\pp$ & $[-0.91,\; +0.43]$ & 161 / 174 & Null overall; Aguvis $-1.72$ $[-3.04, -0.40]$ \\
$\text{C} - \text{B}$ & Scale 50K $\to$ 100K KD (64M) & $-0.50\pp$ & $[-1.28,\; +0.30]$ & 248 / 275 & Aguvis $-2.78$, Multi-Hop $-1.22$ \\
$\text{D} - \text{C}$ & Scale 100K $\to$ 200K KD (64M) & $-0.17\pp$ & $[-0.98,\; +0.65]$ & 258 / 267 & Aguvis $-5.29$, Real PT $-2.67$, Text $+0.58$ \\
$\text{D} - \text{B}$ & Scale 50K $\to$ 200K KD (64M) & $-0.67\pp$ & $[-1.50,\; +0.20]$ & 263 / 299 & \textbf{Aguvis $-8.07$} $[-10.32, -5.82]$, \textbf{PT $-3.67$} $[-6.67, -1.00]$ \\
$\mathbf{E - D}$ & \textbf{Head 64M $\to$ 128M (200K KD)} & $\mathbf{-0.70\pp}$ & $\mathbf{[-1.28,\; -0.13]}$ & 109 / 147 & \textbf{Aguvis $-3.04$} $[-4.63, -1.59]$; \textbf{Real PT $0.00$} \\
$\mathbf{D - A}$ & \textbf{50K Gold $\to$ 200K KD (64M)} & $\mathbf{-0.89\pp}$ & $\mathbf{[-1.76,\; -0.02]}$ & 276 / 324 & \textbf{Aguvis $-7.14$}, \textbf{Real PT $-3.67$} \\
$\mathbf{F - A}$ & \textbf{50K Gold $\to$ 200K Gold + 128M} & $\mathbf{-1.35\pp}$ & $\mathbf{[-2.20,\; -0.48]}$ & 278 / 351 & \textbf{Aguvis $-8.47$}, Multi-Hop $-2.44$ \\
$\mathbf{E - A}$ & \textbf{50K Gold $\to$ 200K KD + 128M} & $\mathbf{-1.59\pp}$ & $\mathbf{[-2.46,\; -0.74]}$ & 258 / 344 & \textbf{Aguvis $-10.19$}, \textbf{Real PT $-3.67$} \\
\bottomrule
\end{tabularx}
\end{table}

\begin{enumerate}[leftmargin=1.6em,itemsep=1.5pt]
  \item \textbf{Text Scales Monotonically Along $\text{B} \to \text{C} \to \text{D}$, While Visual Sub-Tracks Regress:} DJ600 rises $85.00\% \to 85.25\% \to 85.83\%$ (and WaveUI rises $92.36\% \to 94.44\%$ from A to D), yet under $\text{D} - \text{B}$ (fixed 64M, 50K$\to$200K KD) fine-grained GUI (\texttt{Aguvis}) drops $-8.07\pp$ ($58.86\% \to 50.79\%$) and real Perception Test video drops $-3.67\pp$ ($62.67\% \to 59.00\%$, CI $[-6.67, -1.00]$). On synthetic CLEVRER, $\text{B} \to \text{D}$ ticks slightly upward across all three splits (descriptive $+2.22\pp$, predictive $+2.22\pp$, counterfactual $45.83\% \to 47.50\%$ [$+1.67\pp$]), whereas counterfactual CLEVRER remains below frozen base ($64.17\%$) across the 50K--200K arms (\cref{app:repro}), motivating higher real-world visual diversity over synthetic clip repetition.
  \item \textbf{Doubling the Head (64M $\to$ 128M, $\text{E} - \text{D}$) Hurts Aguvis Further:} Overall accuracy drops $-0.70\pp$ (CI $[-1.28, -0.13]$), driven by an extra $-3.04\pp$ Aguvis loss ($[-4.63, -1.59]$) with $0.00\pp$ change on real video---reversing the small-scale 60-item pilot (\cref{app:pilot}). Because 50K$\to$200K varied steps, source mix, clip repetition, and KD coverage simultaneously (and 64M$\to$128M altered both depth and width), these findings serve as correlational diagnostics guiding our 64M head architecture and fixed-step visual recovery study (\textbf{F2}).
\end{enumerate}

\subsection{Selective Distillation Boundaries and Hybrid MoE Runtime Forensics}
\label{sec:forensics}

\begin{itemize}[leftmargin=1.5em,itemsep=1.5pt]
  \item \textbf{Selective Distillation Neutrality:} Paired KD controls ($\text{B} - \text{A} = -0.22\pp$, $\text{E} - \text{F} = -0.24\pp$) spanned zero in accuracy despite Arm~B attaining the lowest six-arm NLL ($1.107$). Under the exact eligibility filter (\texttt{apus/train\_fusion.py}), teacher top-1 probability $\ge 0.99$ occurred on 68.73\% (3,826/5,567) of Stage-1 10K rows but only 44.57\% (8,407/18,862) in Arm~B 50K and 40.28\% (14,514/36,036) in 100K/200K; thus over-peaking alone does not explain KD neutrality, and \texttt{APUS-Reflex4-10M} adopted clean hard-gold training ($w{=}0$).
  \item \textbf{Padding Drift Eliminated via Singleton Forwards:} Right-padded \texttt{batch=16} altered 3/16 Stage-1 probe selections and \texttt{batch=4} triggered Fusion preflight drift; enforcing \texttt{microbatch=1} with 8-question accumulation removes padding drift cleanly.
  \item \textbf{Cross-Environment Numerical Variation:} Because hybrid DeltaNet/MoE kernels exhibit minor non-associative floating-point drift across separate H200 host stacks (\cref{app:repro}), all primary inter-arm comparisons enforce single-process same-GPU adapter swapping (\cref{tab:six_arm,tab:paired_contrasts}) and frozen-matched host baselines (\cref{tab:e1_r41}).
  \item \textbf{Why Decision Projections Stay Isolated (Not Merged):} Merging $r{=}64$ \texttt{Mix15-100K} LoRA back into BF16 shifted 61/5,400 decision argmaxes (net $+0.04\pp$, CI $[-0.20, +0.28]$---near-parity on decisions) \textbf{while mutating 503/600 short-generation answers} (strict EM $83 \to 212/600$). Maintaining request-scoped FP32 hooks or isolated shard-33 BF16 native-decision projections is thus essential for \emph{generation invariance}.
\end{itemize}

\section{System Deployment and Production Serving}
\label{sec:deployment}

\begin{figure}[t]
\centering
\resizebox{0.99\textwidth}{!}{%
\begin{tikzpicture}[
  font=\sffamily\footnotesize,
  >=Stealth,
  lbox/.style={
    rectangle, rounded corners=3.5pt, draw=apusBorder, fill=white,
    line width=0.85pt, align=center, text width=5.9cm, inner sep=5pt
  },
  rbox/.style={
    rectangle, rounded corners=3.5pt, draw=apusBorder, fill=white,
    line width=0.85pt, align=center, text width=7.8cm, inner sep=5pt
  },
  panel/.style={
    rectangle, rounded corners=5pt, draw=#1!60!white, fill=#1!6!white,
    line width=1.0pt, inner sep=7pt
  },
  arr/.style={->, line width=1.15pt, draw=apusSlate},
  arrt/.style={->, line width=1.2pt, draw=apusTeal},
  arrb/.style={->, line width=1.15pt, draw=apusBlue}
]

\node[lbox, fill=apusNavy, text=white, draw=apusNavy] (sh1) {%
  \textbf{Shards 1--32 (Strictly Unmodified)}\\
  {\scriptsize Original \texttt{Qwen4-35B-A3B} Weights (c93e56b8)}\\
  {\scriptsize 30 GDN + 10 QSA + 27L ViT + PLE + MTP}
};
\node[lbox, below=3.5mm of sh1, fill=apusTealLight, draw=apusTeal] (sh33) {%
  \textbf{\color{apusTeal}Shard 33 (Original + Unified Modules)}\\
  {\scriptsize Original Shard-33 Tensors (Unmodified)}\\
  {\scriptsize + 0.617~GB BF16 Native-Decision Copies (30 mats)}\\
  {\scriptsize + 0.353~GB FP32 Head/Loop \textperiodcentered{} + 0.041~GB \texttt{Mix-v6G-5G}}
};
\node[lbox, below=3.5mm of sh33, fill=apusAmberLight, draw=apusAmber] (sha) {%
  \textbf{\color{apusAmber}Startup Integrity \& Isolation Guarantee}\\
  {\scriptsize 114.66~GB Total \textperiodcentered{} \texttt{SHA256SUMS} Verified}\\
  {\scriptsize Bypass: 16/16 Identical Gen \textperiodcentered{} 0.0 Decision Delta}
};

\node[rbox, right=18mm of sh1.north east, anchor=north west, yshift=1.5mm, fill=white, draw=apusSlate] (p8000) {%
  \textbf{Port 8000: High-Concurrency Chat (vLLM / SGLang)}\\
  {\scriptsize \texttt{POST /v1/chat/completions} \textperiodcentered{} Unmodified Qwen4 Index Only}\\
  {\scriptsize Zero Decision Overhead \textperiodcentered{} Native Chat / Code / Tool Parity}
};

\node[rbox, below=8.5mm of p8000, fill=apusBlueLight, draw=apusBlue] (r_gen) {%
  \textbf{\color{apusBlue}\texttt{/v1/generate}} {\scriptsize (Unmodified Qwen4, $\le 65\text{K}$)} \;\textperiodcentered\;
  \textbf{\color{apusBlue}\texttt{/v1/memory}} {\scriptsize (+ \texttt{Mix-v6G-5G}, $\le 10.48\text{M}$)}
};
\node[rbox, below=3mm of r_gen, fill=apusTealLight, draw=apusTeal] (r_nat) {%
  \textbf{\color{apusTeal}\texttt{/v1/decisions (route=native)}}\\
  {\scriptsize Default \textperiodcentered{} Text / 1 Screenshot / 6-Frame Video}\\
  {\scriptsize Isolated Shard-33 BF16 Projections + FP32 Head/Loop \textperiodcentered{} \texttt{depth} $\in \{1,2,3\}$}
};
\node[rbox, below=3mm of r_nat, fill=white, draw=apusTeal, dashed] (r_long) {%
  \textbf{\color{apusTeal}\texttt{/v1/decisions (route=long)}}\\
  {\scriptsize Text-Only Long Document ($\le 10.48\text{M}$ Context)}\\
  {\scriptsize 4,096-tok Chunk Prefill + 512 Sparse + $\le 8{,}192$-tok Evidence Cache ($\ge 242$~GiB NVMe)}
};

\begin{scope}[on background layer]
  \node[panel=apusNavy, fit=(sh1)(sh33)(sha), inner ysep=12pt, yshift=3pt] (panL) {};
  \node[panel=apusTeal, fit=(r_gen)(r_nat)(r_long), inner ysep=12pt, yshift=3pt] (panR) {};
\end{scope}
\node[font=\sffamily\scriptsize\bfseries, text=apusNavy, anchor=north west] at ($(panL.north west)+(3pt,-2pt)$) {SINGLE 33-SHARD SNAPSHOT (114.66 GB)};
\node[font=\sffamily\scriptsize\bfseries, text=apusTeal, anchor=north west] at ($(panR.north west)+(3pt,-2pt)$) {PORT 8001: UNIFIED APUS SERVICE (1$\times$ H200)};

\draw[arr]  (sh1.east) -- ++(5mm,0) |- (p8000.west);
\draw[arrb] ([yshift=-2.5mm]sh1.east) -- ++(9mm,0) |- (r_gen.west);
\draw[arrt] (sh33.east) -- ++(9mm,0) |- (r_nat.west);
\draw[arrb] ([yshift=-3.5mm]sh33.east) -- ++(5mm,0) |- (r_long.west);

\end{tikzpicture}%
}
\caption{\textbf{Self-Contained 33-Shard Delivery Snapshot and Dual-Port Serving Architecture.} One 114.66~GB snapshot serves both high-concurrency OpenAI-compatible chat (Port 8000, unmodified \texttt{Qwen4}) and unified generation, long-context memory, and zero-CoT multimodal decisions (Port 8001) on a single H200. Isolating adapted projections in shard 33 prevents the 503/600 short-generation mutations observed under permanent BF16 LoRA merging.}
\label{fig:deployment}
\end{figure}
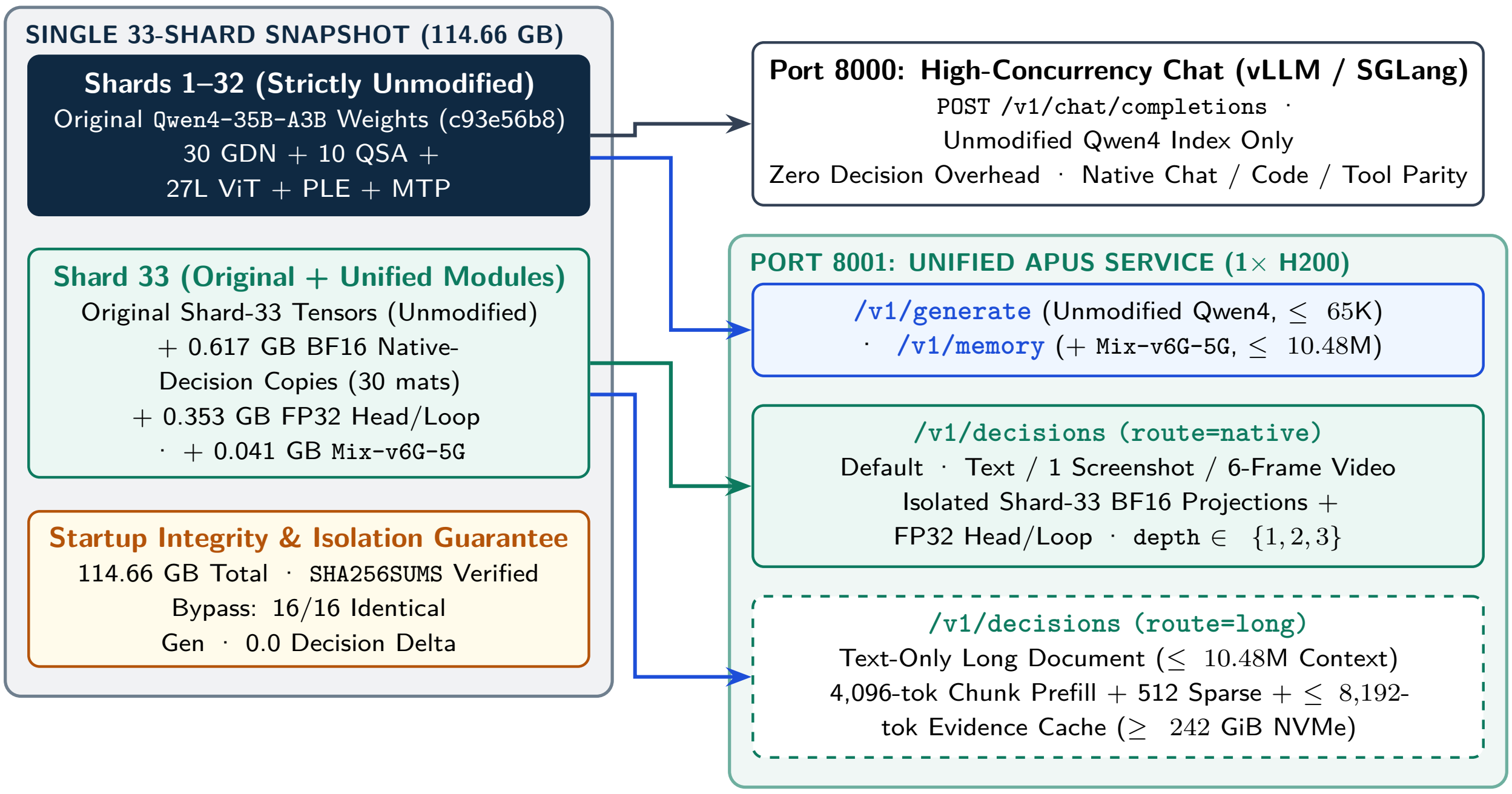

\subsection{Self-Contained Unified Snapshot and Dual-Port Serving}

Anchored on one frozen \texttt{Qwen4-35B-A3B} base model, the \textbf{APUS-Reflex4-10M} delivery snapshot packages all 33 SafeTensors shards (\textbf{114.66~GB} total; \cref{fig:deployment}): shards 1--32 remain strictly unmodified upstream weights (including ${\approx}41.00$~GB PLE), while shard 33 keeps its original tensors alongside \textbf{0.97~GB} of isolated APUS decision parameters (0.617~GB precomputed BF16 native-decision copies of the 30 adapted projections + 0.353~GB FP32 decision head and 6-slot loop) plus the \texttt{Mix-v6G-5G} selector (0.041~GB). Startup verifies \texttt{SHA256SUMS} automatically and supports two clean production paths:

\begin{itemize}[leftmargin=1.5em,itemsep=1.5pt]
  \item \textbf{Unified Service (Port 8001, Single H200 Worker):} Exposes four isolated routes sequentially without mutating original backbone tensors: (1) \texttt{POST /v1/generate} (unmodified \texttt{Qwen4}, default 8,192 up to 65,536 tokens, \texttt{max\_new\_tokens} 1--4,096); (2) \texttt{POST /v1/memory} (unmodified \texttt{Qwen4} + \texttt{Mix-v6G-5G}; native RoPE $\le 1{,}048{,}576$ tokens in RAM; YaRN $10\times$ + NVMe FlashKV up to 10,485,760 total tokens requiring $\ge 202$~GiB free NVMe scratch); (3) \texttt{POST /v1/decisions (route=native)} (default; text plus optional 1 screenshot or 6 ordered RGB frames under trusted \texttt{APUS\_MEDIA\_ROOT}, $\le 16$~MiB/file, through isolated shard-33 copies + FP32 head/loop at optional integer \texttt{depth} $\in \{1,2,3\}$, default 3, \texttt{auto} rejected); and (4) \texttt{POST /v1/decisions (route=long)} (text-only long-document decisions up to 10,485,760 tokens, $\le 512$-token suffix, $\le 8{,}192$-token evidence readback window, requiring $\ge 242$~GiB free NVMe scratch).
  \item \textbf{Standard High-Concurrency Chat Serving (Port 8000, vLLM / SGLang):} Loads strictly the original unmodified \texttt{Qwen4} index for OpenAI-compatible \texttt{/v1/chat/completions} without activating \texttt{Mix}, the decision head, or latent refinement. (Clients migrating from legacy \texttt{APUS-Reflex2.1} endpoints require a lightweight route translator to target \texttt{/v1/generate}, \texttt{/v1/memory}, and \texttt{/v1/decisions}.)
\end{itemize}

\newpage
\section{Related Work, Limitations, and Open Roadmap}
\label{sec:related_limitations}

\subsection{Related Work}

\paragraph{Latent-Space Recurrence and Looped Transformers.}
Universal Transformers~\cite{dehghani2019universal}, Coconut~\cite{hao2024coconut}, and recurrent-depth transformers such as Huginn~\cite{geiping2025huginn} iterate over deep backbone blocks or continuous autoregressive latents. APUS-Reflex4-10M decouples encoding from refinement by running the 35B backbone once per token and confining $T_2, T_3$ to a 64M+24M slot module, achieving sub-200ms zero-CoT latency and rapid pass convergence on a single H200, with standalone \texttt{T1-only} versus recurrent ablations scoped in \textbf{F1}.

\paragraph{Weight-Invariant Adaptation and Calibration.}
While LoRA~\cite{hu2022lora} and ms-swift~\cite{zhao2024msswift} workflows typically merge adapters into BF16 weights, our merge diagnostic (\cref{sec:forensics}) demonstrates that permanent merging mutates 503/600 short-generation answers despite decision near-parity ($+0.04\pp$), motivating request-scoped FP32 hooks or isolated shard-33 copies. For ordinal contracts we combine cross-entropy with the strictly proper Ranked Probability Score~\cite{epstein1969rps} and benchmark raw NLL against 5-fold temperature scaling.

\paragraph{Sparse Long-Context Attention and Tiered KV Storage.}
Systems such as DeepSeek NSA~\cite{yuan2025nsa}, Qwen4 QSA~\cite{qwen2026qwen4}, MiniMax MSA2~\cite{minimax2026msa2}, and MFlashKV~\cite{minimax2026mflashkv} co-design native sparse attention and SSD KV offloading. Our companion HASA-2.0 / APUS-FlashKV technical report develops a weight-invariant sparse-memory subsystem for frozen backbones; inside APUS-Reflex4-10M, it provides an integrated 10M-scale memory pathway whose capacity parity is tracked distinctly from full multi-depth recall (\textbf{F3}).

\subsection{Limitations and Open Evaluation Roadmap (F1--F4)}

To keep empirical claims rigorously bounded, we summarize four current boundaries and map them directly onto four timestamp-frozen follow-up studies (\cref{tab:followup_roadmap} and \cref{app:roadmap}): (1) all V1 scores come from the 6,000-item Dev split reused during model selection, while external/CoT Pareto baselines, long-form generation parity, and single-shot unlock of the sealed 4,000-item \texttt{V1 Confirm} split are scheduled under \textbf{F4}; (2) component-level ablations separating multi-pass training supervision (\cref{eq:refine_obj}) from inference-time pass depth are scheduled under \textbf{F1}, while unified 10M H200 smoke probes verify runtime capacity and bit-exact parity (TTFT 755.62~s) with needle recovery limited to 8K under the 512-token remote-window compatibility setting, leaving full multi-depth recall to \textbf{F3}; (3) visual inputs use uniform 6-frame sampling and \texttt{route=long} is currently text-only; and (4) callers explicitly select serving routes and optional integer \texttt{depth} $\in \{1,2,3\}$ (\texttt{auto} rejected), while training ran on our customized \texttt{ms-swift} infrastructure (\cref{app:repro}) with a sanitized public manifest planned alongside \textbf{F4}.

\begin{table}[t]
\centering
\scriptsize
\setlength{\tabcolsep}{4pt}
\caption{\textbf{Planned Follow-Up Evaluation Roadmap (F1 to F4)} closing the four open scientific and systems tracks identified in this release (exact thresholds and endpoints to be timestamp-frozen prior to GPU launch).}
\label{tab:followup_roadmap}
\begin{tabularx}{\textwidth}{l P{3.7cm} L c}
\toprule
\textbf{Track} & \textbf{Controlled Comparison} & \textbf{Protocol Scope \& Targets to Freeze Pre-Launch} & \textbf{Status} \\
\midrule
\textbf{F1} & Standalone \texttt{T1-only} vs.\ param-matched non-recurrent head vs.\ compressed loop vs.\ \texttt{evidence\_kv} & Fixed 100K Mix15 corpus, seed, and host; freeze single primary contrast, effect threshold, pair-level Dual-CF CI rule, and multiplicity control & \roadmaptag{Future Work} \\
\textbf{F2} & Fixed 64M head on curated real-visual mix (synthetic-replacement vs.\ 500K append) & Freeze rank, step budget, and reference host; integer V1 Dev floors: Aguvis $\ge 454/756$ ($\ge 60.05\%$), Real PT $\ge 189/300$ ($\ge 63.00\%$), CLEVRER-CF $\ge 77/120$ (matching Six-Arm Base; Release-host Base is $73/120$) & \roadmaptag{Future Work} \\
\textbf{F3} & Native QSA vs.\ HASA T1 vs.\ Unified T3 vs.\ Oracle across 128K / 1M / 10M & Freeze per-length scene counts, needle depths, accuracy and evidence-recall floors, TTFT/P95 caps, and RAM/NVMe scratch bounds & \roadmaptag{Future Work} \\
\textbf{F4} & External/CoT baselines; native vs.\ mounted-bypass gen; single-shot \texttt{V1 Confirm} (4K) & Freeze model versions, CoT token budgets, long-form gen non-inferiority margin, single candidate lock, and blind Confirm unlock rule & \roadmaptag{Future Work} \\
\bottomrule
\end{tabularx}
\end{table}

\section{Conclusion}
\label{sec:conclusion}

\textbf{APUS-Reflex4-10M} establishes a unified, weight-invariant dual-pathway foundation architecture that brings together unmodified open-ended generation, zero-CoT multimodal structured decision-making, and 10M-scale sparse memory serving over a single \texttt{Qwen4-35B-A3B} hybrid MoE spine. Across strictly environment-matched evaluations on APUS Decision Benchmark V1 Dev, request-scoped \texttt{L28}--\texttt{L39} surgical attention adaptation paired with our 64.12M bidirectional decision head lifts accuracy from $51.44\% \to 56.00\%$ ($+4.56\pp$; Dual-CF $2.19\times$) in the six-arm control and from $51.63\% \to 59.63\%$ ($+8.00\pp$; NLL $2.596 \to 1.215 \text{ [CV temp]} \to 1.048$) in our released \textbf{APUS-Reflex4-10M} model, sustains 109--171~ms P50 zero-CoT multimodal latency on a single H200 (\texttt{S50-R32}), preserves exact generation bypass across probes, and deploys as a single self-contained 33-shard delivery snapshot. Together with our scaling, convergence, and 10M-capacity diagnostics, this work delivers a production-grade unified decision foundation and a disciplined four-track roadmap (\textbf{F1}--\textbf{F4}) for next-generation APUS-Reflex models.

\bibliographystyle{plainnat}
\bibliography{references}

\clearpage
\appendix
\section{Exact Layer-Wise Surgical LoRA Allowlist (\texttt{L28}--\texttt{L39})}
\label{app:lora}

\Cref{tab:lora_allowlist} enumerates all 30 attention projections permitted under the surgical LoRA policy. All early language layers (\texttt{L00}--\texttt{L27}), all 256 routed + 1 shared MoE experts and routers, the 27-layer ViT, the multimodal merger, PLE, and embeddings remain strictly frozen ($0.0\%$ modified).

\begin{table}[H]
\centering
\scriptsize
\vspace{-3pt}
\caption{\textbf{Exact Parameter Breakdown of the 30-Matrix L28--L39 Surgical LoRA Allowlist.} Six-Arm A--F and E1 use $r{=}32$ (6,782,976 FP32 parameters); \texttt{APUS-Reflex4-10M} (Release) uses $r{=}64$ (13,565,952 parameters); $r{=}16$ is shown for theoretical capacity reference only.}
\label{tab:lora_allowlist}
\setlength{\tabcolsep}{4.5pt}
\resizebox{\textwidth}{!}{%
\begin{tabular}{l l l c r r r r}
\toprule
\textbf{Layers (0-Idx)} & \textbf{Attn Type} & \textbf{Target Projection} & \textbf{Shape $(d_{\text{out}}, d_{\text{in}})$} & \textbf{Params/$r$} & \textbf{$r{=}16$ (Theor.)} & \textbf{$r{=}32$ (6-Arm)} & \textbf{$r{=}64$ (Release)} \\
\midrule
28--30, 32--34, 36--38 (9L) & Gated DeltaNet & \texttt{linear\_attn.in\_proj\_qkv} & $(8192, 2048)$ & 92,160 & 1,474,560 & 2,949,120 & 5,898,240 \\
28--30, 32--34, 36--38 (9L) & Gated DeltaNet & \texttt{linear\_attn.out\_proj} & $(2048, 4096)$ & 55,296 & 884,736 & 1,769,472 & 3,538,944 \\
31, 35, 39 (3L) & Global QSA & \texttt{self\_attn.q\_proj} & $(8192, 2048)$ & 30,720 & 491,520 & 983,040 & 1,966,080 \\
31, 35, 39 (3L) & Global QSA & \texttt{self\_attn.k\_proj} & $(512, 2048)$ & 7,680 & 122,880 & 245,760 & 491,520 \\
31, 35, 39 (3L) & Global QSA & \texttt{self\_attn.v\_proj} & $(512, 2048)$ & 7,680 & 122,880 & 245,760 & 491,520 \\
31, 35, 39 (3L) & Global QSA & \texttt{self\_attn.o\_proj} & $(2048, 4096)$ & 18,432 & 294,912 & 589,824 & 1,179,648 \\
\midrule
\rowcolor{apusRowHi}
\textbf{Total (12L, 30 mats)} & \textbf{9 Lin + 3 Glob} & \textbf{30 Attention Projections} & --- & \textbf{211,968} & \textbf{3,391,488} & \textbf{6,782,976} & \textbf{13,565,952} \\
\bottomrule
\end{tabular}%
}
\end{table}

\section{Stage-1/2 Baselines and Reproducibility Hyperparameters}
\label{app:stage1}
\label{app:repro}

\paragraph{Stage-1 \& Stage-2 Frozen Readout Calibration Details.}
{\small On the 300-question independent text holdout split (disjoint parents), the 26,638-parameter Stage-1A shared head improved accuracy from 187/300 (62.33\%) to \textbf{226/300 (75.33\%, $+13.00\pp$, 95\% CI $[+7.67, +18.33]$, 53 wins / 14 losses)}, reducing overall CE from $1.819 \to \mathbf{0.612}$, Brier score from $0.642 \to \mathbf{0.340}$, and 10-bin ECE from $0.291 \to \mathbf{0.039}$. Binary \texttt{noul} AUROC rose from $0.778 \to \mathbf{0.895}$ ($49 \to 67/80$). On the small 20-question ordinal \texttt{score} holdout slice, RPS fell from $0.352 \to \mathbf{0.214}$ while exact accuracy remained unchanged at $10/20$. On option-swap auditing, accuracy across \textbf{64 individual ordering instances} rose from $44 \to 56/64$ (12 wins / 0 losses), while across the \textbf{32 paired scenarios}, swap consistency rose from $21/32 \to 28/32$ and \texttt{both\_correct} rose from $18 \to 26/32$ ($+8$ net pairs). On the balanced 300-item Stage-2 multimodal dev set (100 GUI, 100 CLEVRER video, 100 HelpSteer2 rating), the dev-selected 80/10/10 mix (\texttt{V4}) reached $63.00\%$ (NLL $0.949$) vs.\ text-only \texttt{V0} $59.78\%$ ($+3.22\pp$, CI $[+0.11, +6.33]$) and raw readout $61.00\%$ (NLL $1.785$), while differing from runner-up \texttt{V3} by only $+0.78\pp$ (CI $[-1.44, +3.00]$, with \texttt{V3} attaining slightly lower NLL $0.945$). Scaling to 10K ($3$ epochs, $939$ optimizer steps) reached \textbf{64.11\%} (NLL $0.888$, RPS $0.176$) vs.\ $2.5\text{K}\times 12\text{ epochs}$ ($948$ optimizer steps; equal 30,000 question exposures, slightly unmatched step count) at $60.33\%$ (NLL $1.286$, $+3.78\pp$, CI $[+0.22, +7.33]$).\par}

\paragraph{Reproducibility Hyperparameters, Software Provenance, and Manifest Scope.}
{\small
\begin{itemize}[leftmargin=1.5em,itemsep=1pt,topsep=2pt]
  \item \textbf{Frozen Base Snapshot:} \texttt{Qwen/Qwen4-35B-A3B}, revision {\scriptsize\texttt{c93e56b88723044caa5fb44d752795e41f7a0cc8}};\\
  \texttt{config.json} SHA-256: {\scriptsize\texttt{14f1a7430d1af641c545ad54bff3c0541994dc5a8061cd58245ff6f484a0b1ba}}
  \item \textbf{Six-Arm Fusion Optimization (Arms A--F):} \texttt{AdamW} ($\text{weight\_decay} = 0.01$), head \& loop LR $1 \times 10^{-4}$, LoRA LR $5 \times 10^{-5}$, 5\% linear warmup + cosine decay to 10\%, grad norm clip $1.0$, singleton forward (\texttt{microbatch=1}) with 8-question accumulation, 1 epoch, seed 42, \texttt{grouped\_mm} MoE kernels, BF16 backbone with FP32 decision/LoRA modules (\texttt{PyTorch 2.8.0+cu128}, single NVIDIA H200 per arm).
  \item \textbf{APUS-Reflex4-10M Optimization:} Dual NVIDIA H200, 100,000 hard-gold questions (\texttt{Mix15-100K}, 12,500 steps, global batch 8, per-GPU singleton forward, seed 42, $w{=}0$), 64M head + 6-slot loop + $r{=}64$ LoRA ($101{,}882{,}371$ trainable params), LR $1 \times 10^{-4}$ (head/loop) / $5 \times 10^{-5}$ (LoRA), 625-step warmup + cosine decay to 10\%, grad clip $1.0$, train max length $65{,}536$, V1 eval max length $8{,}192$, 48 max new tokens for short generation.
  \item \textbf{Training Infrastructure \& Manifest Disclosure:} Training ran on our customized \texttt{ms-swift} training framework (pinned commit prefix \texttt{02963d3a}; exact parity with upstream public packages has not been independently audited). Earlier pools (50K--200K) underwent retrospective overlap audits against V1, whereas 500K and Mix15 applied prospective V1 exclusion manifests. A sanitized public claim-to-receipt manifest (SHA-256 digests, scoring scripts, and aggregate Dev/Confirm tables) is planned alongside follow-up study \textbf{F4}.
  \item \textbf{Environment Parity \& Auxiliary Diagnostic Notes:} Across separate H200 hosts, identical frozen checkpoints split into deterministic hardware-stack clusters (up to 937 frozen decision argmax and 313 short-gen differences), and on V1 Dev's 48-token non-thinking short-generation regression probe (where Math/Code scored 0/150 due to the 48-token truncation cap), environment-matched clusters scored 83/600 strict EM (156/600 stripped) vs.\ 80/600 (150/600 stripped). On synthetic CLEVRER counterfactuals (frozen base $64.17\%$), six-arm drops ($-18.33\pp$ in B, $-16.67\pp$ in D, $-14.17\pp$ in E) appeared by 50K. An auxiliary trio-ordering run ($57.98\%$ vs.\ $58.35\%$ first-pass Mix15 reference, $-0.37\pp$, CI $[-1.26, +0.54]$) resumed from step 250 after stalling past step 290 while varying both trio order and loss, and is omitted from the main controlled tables.
\end{itemize}
}

\section{Four-Architecture Capacity Pilot (1,000 Questions)}
\label{app:pilot}

{\small Prior to committing compute to the 800,000-exposure six-arm matrix, we screened four head/LoRA capacity combinations on 1,000 training questions evaluated against a 60-item multimodal dev set (\cref{tab:pilot_capacity}). On this 60-item screening split, $r{=}32$ won 5 of 6 accuracy cells (while $r{=}64$ edged out $r{=}32$ on \texttt{64M/100K-KD} [34 vs.\ 33/60] and achieved the best 128M T3 NLL [0.953 vs.\ 0.963]). We selected $r{=}32$ for the six-arm matrix, while subsequent release training successfully scaled to $r{=}64$ on 100K data. Furthermore, the 128M head's small-sample pilot advantage reversed decisively at 200K scale on the 5,400-question V1 Dev benchmark (\cref{tab:six_arm}), illustrating why small screening sets cannot definitively eliminate ranks or lock capacity hyperparameters.\par}

\begin{table}[H]
\centering
\footnotesize
\caption{\textbf{Early 1,000-Question Capacity Screening Pilot} (60-item multimodal dev set; exploratory only).}
\label{tab:pilot_capacity}
\resizebox{\textwidth}{!}{%
\begin{tabular}{l r r r r r}
\toprule
\textbf{Architecture (Head / LoRA)} & \textbf{Trainable Params} & \textbf{50K Pool Gold} & \textbf{50K Pool KD} & \textbf{100K Pool KD} & \textbf{Best T3 NLL$\downarrow$} \\
\midrule
\rowcolor{apusRowHi}
\texttt{64M / r32} (Six-Arm Default) & 95.10M & 35 / 60 & 34 / 60 & 33 / 60 & \textbf{0.926} \\
\texttt{128M / r32} & 158.81M & 37 / 60 & \textbf{38 / 60} & \textbf{38 / 60} & 0.963 \\
\texttt{64M / r64} (Release Config) & 101.88M & 33 / 60 & 32 / 60 & 34 / 60 & 0.954 \\
\texttt{128M / r64} & 165.59M & 33 / 60 & 34 / 60 & 36 / 60 & 0.953 \\
\bottomrule
\end{tabular}%
}
\end{table}

\section{Planned Follow-Up Evaluation Protocols (F1--F4)}
\label{app:roadmap}

{\small To systematically close the four open scientific and systems questions documented in this technical report, the following follow-up evaluation protocols will have their exact thresholds, primary endpoints, and multiplicity rules timestamp-frozen prior to GPU execution:
\begin{enumerate}[leftmargin=1.6em,itemsep=1pt,topsep=2pt]
  \item \textbf{F1 (Controlled Non-Recurrent vs.\ Recurrent Ablation):} To separate the training-time regularization effect of multi-pass supervision from test-time recurrence, train and evaluate matched standalone \texttt{T1-only}, parameter-matched non-recurrent head, compressed loop, and \texttt{evidence\_kv} loop on identical 100K Mix15 data, seed, and host, freezing a single primary contrast, effect threshold, pair-level Dual-CF CI rule, and multiplicity control beforehand.
  \item \textbf{F2 (Fixed-Capacity Real-Visual Scaling Repair):} Freeze the 64M head, adapter rank, step budget, and reference host; compare synthetic-video replacement against 500K appending; and verify integer V1 Dev hit floors: Aguvis $\ge 454/756$ ($\ge 60.05\%$), Perception Test $\ge 189/300$ ($\ge 63.00\%$), and CLEVRER-CF $\ge 77/120$ (matching the Six-Arm same-GPU Frozen Base; note the Release-host Frozen Base is $73/120$).
  \item \textbf{F3 (10M Multi-Depth Recall and Integrated Long-Doc Decisions):} Freeze per-length scene counts, needle depths, accuracy and evidence-recall floors, TTFT/P95 caps, and local scratch/RAM bounds before running the 128K / 1M / 10M suite combining \texttt{Mix-v6G-5G}, FlashKV, and \texttt{DecisionFusion}.
  \item \textbf{F4 (External/CoT Baselines, Long-Form Generation Parity, and Blind Confirm Unlock):} Freeze model versions, CoT token budgets, and non-inferiority margins; evaluate native \texttt{Qwen4} direct answer, constrained decoding, multi-budget CoT, frozen linear/temperature baselines, and $\ge 1$ external VLM/LLM on V1; verify long-form generation parity (native vs.\ mounted-bypass); and unlock the sealed 4,000-question \texttt{V1 Confirm} split exactly once alongside a sanitized claim-to-receipt manifest.
\end{enumerate}
}

\end{document}